\documentclass[10pt,twocolumn,letterpaper]{article}

\usepackage[pagenumbers]{cvpr}
\usepackage{booktabs}
\usepackage{multirow}
\usepackage{xspace}
\usepackage{amsmath,amssymb}
\usepackage{tikz}
\usetikzlibrary{arrows.meta,positioning,fit,calc,shapes.geometric,backgrounds}
\usepackage{array}
\usepackage{colortbl}

\definecolor{cvprblue}{rgb}{0.21,0.49,0.74}
\usepackage[pagebackref,breaklinks,colorlinks,allcolors=cvprblue]{hyperref}

\usepackage{multirow}
\usepackage{booktabs,graphicx}
\usepackage[table]{xcolor}
\usepackage{tabularx}
\usepackage{capt-of}

\def\paperID{13635}
\def\confName{CVPR}
\def\confYear{2027}

\title{DriveMem: Graph Memory for Experience-Guided Trajectory Selection in Autonomous Driving}

\iftoggle{cvprfinal}{%
  \author{%
    Haipeng~Liu\textsuperscript{1}\quad
    Ben~Lu\textsuperscript{1}\quad
    Huimin~Wang\textsuperscript{1}\quad
    Yiming~Shu\textsuperscript{2}\quad
    Pei~Liu\textsuperscript{3}\\[2pt]
    Bihao~Cui\textsuperscript{1}\quad
    Teng~Zhang\textsuperscript{1}\quad
    Kun~Zhan\textsuperscript{1}\quad
    Jun~Ma\textsuperscript{3}\\[5pt]
    {\normalsize \textsuperscript{1}Li Auto Inc.\qquad
    \textsuperscript{2}The University of Hong Kong}\\
    {\normalsize \textsuperscript{3}The Hong Kong University of Science and Technology (Guangzhou)}%
  }
  \hypersetup{%
    pdftitle={\thetitle},
    pdfauthor={Haipeng LIU, Ben Lu, Huimin Wang, Yiming Shu, Pei Liu, Bihao Cui, Teng Zhang, Kun Zhan, Jun Ma}%
  }
}{%
  \author{Anonymous CVPR submission\\Paper ID \paperID}
}

\begin{document}
\maketitle


\begin{abstract}
Autonomous driving planners often generate multiple plausible trajectory
proposals for the same scene. The challenge is to select the safest and most
effective proposal when these candidates lead to different driving outcomes.
We introduce DriveMem, a graph-memory framework for experience-guided
selection from multimodal trajectory proposals. During offline candidate
evaluation, DriveMem evaluates the selected trajectory and its alternatives.
Successful selections and improved alternatives are organized into prototypes
indexed by observable driving conditions and linked to their trajectory
records. At inference time, a bounded, rarity-aware memory retrieves related
prototypes, while a residual critic combines retrieved trajectory features
with planner and scene features to predict each candidate's score change
relative to the original choice. A risk gate switches candidates only when
the predicted aggregate gain exceeds a calibrated threshold, and the predicted
safety-score decreases remain within a specified tolerance. DriveMem achieves
91.6 PDMS on NAVSIM v1, 88.1 EPDMS on NAVSIM v2, and 24.67 combined EPDMS on
NAVHARD. It also achieves the lowest reported displacement error at both
3\,s and 5\,s on the validation and test splits of WOD-E2E. These results
show that offline-evaluated experience can improve selection among multimodal
trajectory proposals without retraining the base planner or generating
trajectories outside its candidate set.

\end{abstract}

\section{Introduction}
\label{sec:intro}

\begin{figure}
    \centering
    \includegraphics[width=1.0\linewidth]{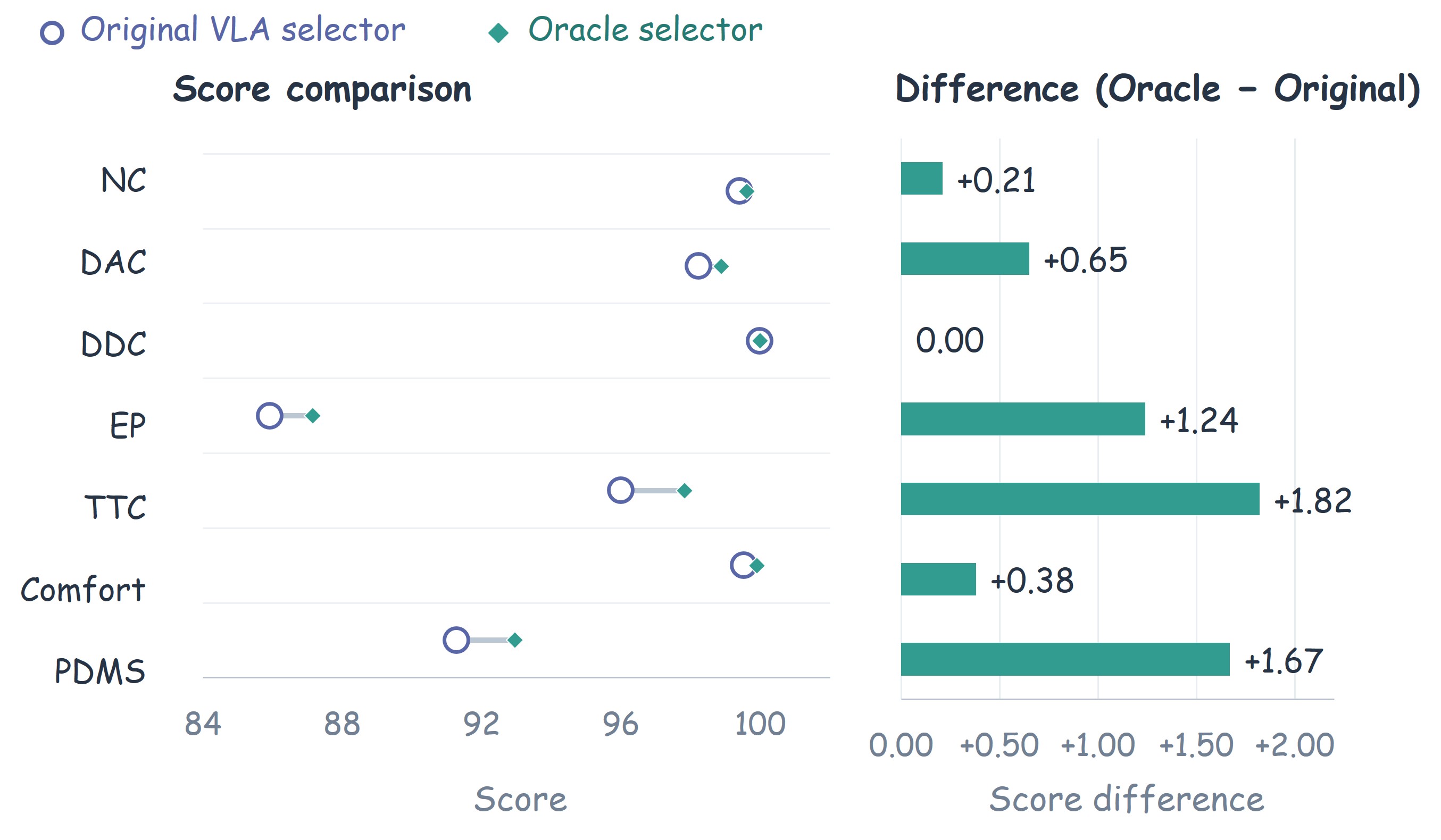}
    \caption{\textbf{Selection headroom in a fixed multimodal proposal set.}
    The Original DriveWorld-VLA selector and the oracle choose from the same
    candidate trajectories. The oracle uses the realized outcome of each
    candidate to select the best one and therefore provides an upper bound for
    trajectory re-ranking. It improves most planning metrics and increases
    PDMS by 1.67 points.}
    \label{fig:selection-headroom}
\end{figure}

Autonomous driving planners often generate several candidate trajectories for
the same scene. These candidates describe different behaviors, such as
maintaining speed, yielding, or changing lanes, and are useful when the best
choice depends on how surrounding traffic evolves
~\cite{chen2024vadv2,liao2025diffusiondrive,xing2025goalflow,liu2026driveworld}.
However, generating multiple candidates does not guarantee that the planner
will choose the most suitable one. For example, during a merge, the selected
trajectory may maintain speed and make progress but leave too little space
for the merging vehicle, while another candidate may yield earlier.

Fig.~\ref{fig:selection-headroom} illustrates this selection problem. The
Original Vision-Language-Action (VLA) selector and the oracle choose from the same candidate
set. The oracle has access to the realized outcome of every candidate and
therefore selects the best one. It improves the aggregate PDMS by 1.67 points
and improves most individual planning metrics. Since these future outcomes are
unavailable at deployment time, the oracle is only an upper bound. Its
performance gap shows that the existing candidate set still contains room for
better selection. The central question is therefore how to replace the
original choice with a better candidate without using future ground-truth
outcomes.

This problem is related to, but different from, prior work on
experience-guided driving. DiLu retrieves past experiences for
language-based decisions, while RAG-Driver retrieves expert demonstrations
for control prediction and explanations~\cite{wen2024dilu,yuan2024rag}.
Other methods use retrieval for trajectory planning. VLADriver-RAG retrieves
scene-level priors for trajectory generation, and Auto-JEPA retrieves
executable trajectories from a fixed trajectory bank before ranking them for
the current scene~\cite{zhao2026vladriver,yang2026auto}. DriveMem uses
retrieved trajectories as references for evaluating the candidates generated
by the current planner. The final trajectory is always selected from the
current candidate set.

Learning such a selection rule requires supervision that compares alternative
trajectories from the same driving state. Offline replay provides this
supervision: it evaluates the selected trajectory and the other available
candidates, showing which candidate improves the planning score while
preserving the required safety criteria
~\cite{dauner2024navsim,li2025hydra}. Related work uses failure feedback to
improve trajectory planners. ELF-VLA uses structured feedback to guide
improved rollouts during reinforcement learning, while DriveVLA-M0 retrieves
failure cases to adapt its action decoder at test time
~\cite{luo2026unleashing,xing2026drivevla}. DriveMem instead uses replay
feedback to improve selection among existing candidates, without retraining
the planner or generating new trajectories.

We introduce \textbf{DriveMem}, a graph-memory framework for selecting among
multimodal trajectory proposals. During offline replay, DriveMem evaluates
the trajectory selected by the current decision state together with the
remaining candidates. Successful selections and improved alternatives are
organized into prototypes indexed by observable driving conditions, with each
prototype linked to its trajectory records. A bounded memory combines utility
and rarity to preserve useful references from different driving conditions.
At inference time, DriveMem retrieves related prototypes, compares them with
the current candidates, and uses a residual critic to predict each
candidate's score change relative to the original DriveWorld-VLA choice. A
risk gate switches to another candidate only when its predicted aggregate
gain exceeds a calibrated threshold and its predicted decreases in safety
scores remain within the allowed tolerance.

DriveMem can also be updated across offline evaluation rounds. Newly
evaluated trajectories extend the archive and provide supervision for
refitting the critic. We study this update process separately from the fixed
protocol used for the main benchmark results. Throughout training and
evaluation, the base planner remains frozen, and DriveMem selects only from
the candidates generated for each scene.
Our contributions are as follows.

\begin{itemize}
    \item \textbf{Bounded, rarity-aware trajectory memory.}
    We organize offline-evaluated trajectories into prototypes indexed by
    observable driving conditions and combine utility with rarity to preserve
    useful references under a bounded memory budget.

    \item \textbf{Offline experience for memory and critic training.}
    We identify successful selections and improved alternatives through
    candidate evaluation. The same evaluations supervise a residual critic
    that predicts score changes relative to the original VLA choice.

    \item \textbf{Experience-guided multimodal trajectory selection.}
    We combine retrieved trajectory references with candidate geometry and
    planner features, and use a calibrated risk gate to decide when a switch
    is warranted.

    \item \textbf{Results across driving benchmarks.}
    DriveMem obtains 91.6 PDMS on NAVSIM v1 and 88.1 EPDMS on NAVSIM v2.
    On NAVHARD, it achieves 24.67 combined EPDMS. It also achieves the
    lowest ADE among the compared methods at both 3\,s and 5\,s on the
    validation and test splits of WOD-E2E.
\end{itemize}
\section{Related Work}
\label{sec:related}

\subsection{Trajectory evaluation in driving planners}

Candidate selection is central to learned motion planning. Prior methods score
feasible trajectories with learned cost volumes~\cite{zeng2019end} or model
alternatives through probabilistic prediction~\cite{chen2024vadv2}, diffusion
~\cite{liao2025diffusiondrive}, and flow matching~\cite{xing2025goalflow}.
Ranking supervision is provided by simulation-based measures
~\cite{dauner2024navsim}, distilled driving rules~\cite{li2025hydra}, or
candidate filtering for safety~\cite{yao2026drivesuprim}.

World models evaluate candidates by predicting scene evolution
~\cite{zheng2025world4drive,liu2026driveworld}. Related methods estimate
trajectory-conditioned risks~\cite{zhou2026safedrive} or supervise predicted
states with simulated outcomes~\cite{pei2026world4scorer}. DriveMem also
simulates unselected proposals, but predicts their metric changes relative to
the base planner's choice using retrieved cases, making the switching
threshold the required predicted improvement.

\begin{figure*}[t]
    \centering
    \includegraphics[width=0.8\linewidth]{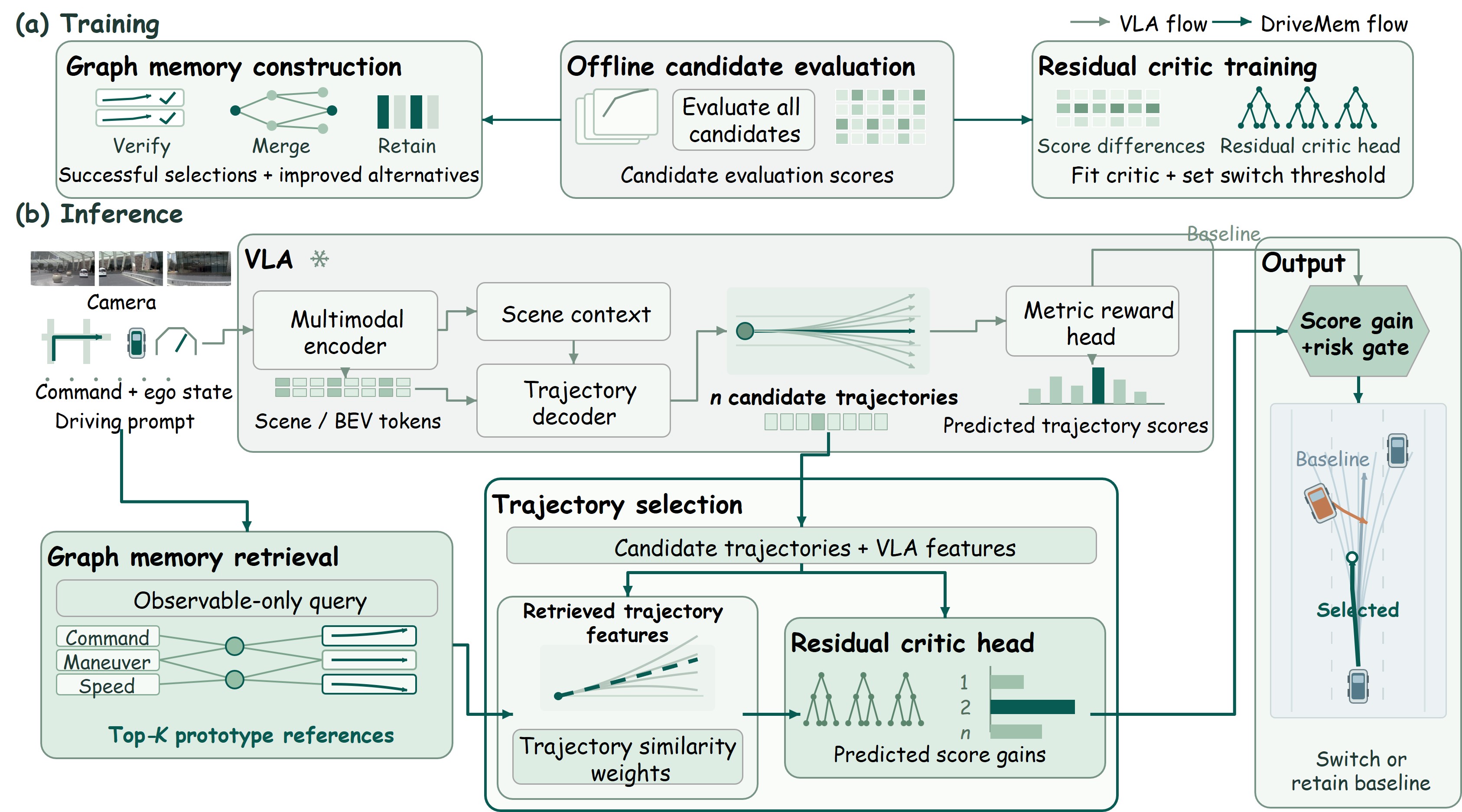}
    \caption{\textbf{DriveMem framework for experience-guided trajectory
selection.}
\textbf{(a) Training.} Offline candidate evaluation scores all candidate
trajectories after the current selection is recorded. Successful selections
and improved alternatives update the graph memory, while score differences
train the residual critic. The switch threshold is set using a separate
calibration subset.
\textbf{(b) Inference.} The fixed VLA produces multimodal candidate
trajectories. DriveMem retrieves prototype references using decision-time
information and predicts the score gain of each candidate. The score-gain
and risk gate switches to the highest-gain candidate only when the safety
check and switch threshold are satisfied; otherwise, it keeps the VLA
baseline.}
    \label{fig:drivemem-framework}
\end{figure*}

\subsection{Experience retrieval and graph memory}

Experience retrieval supports driving at the reasoning, temporal, and planning
levels. DiLu and Agent-Driver retrieve experience for scene reasoning
~\cite{wen2024dilu,mao2023language}, while AD-Memo carries observations
across frames within an episode~\cite{yan2026vision}. Other methods retrieve
examples for action prediction~\cite{wang2025rad}, diffusion planning
~\cite{ding2025realdrive}, or trajectory generation
~\cite{zhao2026vladriver}. DriveMem retrieves trajectory references to assess
proposals already available in the current scene.

Memory representation determines which comparisons retrieval supports. Neural
Episodic Control links states to action values~\cite{pritzel2017neural};
graph-based methods organize conceptual associations
~\cite{gutierrez2024hipporag}, related memories~\cite{xu2026mem}, and
semantic insights~\cite{anokhin2024arigraph,zhang2026g}. Experience Memory
Graph stores graph edits derived from failed and expert trajectories as
reusable corrections~\cite{wang2026experience}. DriveMem instead indexes
observable driving conditions with behavior prototypes linked to cases.
Corrections are derived by comparing proposals in the same simulated scene,
and a switch is made only when the current candidates and predicted outcomes
support it.

\section{Methodology}
\label{sec:method}

\subsection{Overview}
\label{sec:drivemem-overview}

Fig.~\ref{fig:drivemem-framework} summarizes the training and inference
process of DriveMem. During training, offline candidate evaluation scores
all candidate trajectories after the current selection is recorded. These
scores are used to construct the trajectory memory and train the residual
critic head. At inference, the VLA produces multiple candidate trajectories,
graph memory retrieval provides similar trajectory references, and the
score gain and risk gate determine whether to switch from the VLA baseline.

Let $x_t$ denote the current observation, route command, and ego state. A
fixed VLA planner $f_\theta$ produces a set of candidate trajectories:
\begin{equation}
\begin{aligned}
(\mathcal T_t,i_b,Z_t,P_t,\xi_t)
&=f_\theta(x_t),\\
\mathcal T_t
&=\{\tau_{t,i}\}_{i=1}^{n},
\qquad
\tau_{t,i}\in\mathbb R^{H\times3}.
\end{aligned}
\label{eq:drivemem-planner}
\end{equation}

Here, $n$ is the number of candidate trajectories and $H$ is the prediction
horizon. The index $i_b$ denotes the original VLA choice, and
$b_t=\tau_{t,i_b}$ denotes the corresponding baseline trajectory.
$Z_t$ contains candidate embeddings, $P_t$ contains predicted trajectory
scores and other planner outputs, and $\xi_t$ contains scene features
available at decision time. The VLA parameters remain fixed during memory
construction, critic training, threshold setting, and evaluation.

DriveMem has three main steps: constructing trajectory memory from offline
candidate evaluation, retrieving similar trajectory prototypes, and
selecting a candidate with a score gain and risk gate. Historical
trajectories provide information for selection, but they are never used as
replacement actions. The decision state is
\begin{equation}
\Pi=(\mathcal G,g_\phi,\eta),
\label{eq:drivemem-state}
\end{equation}
where $\mathcal G$ is the active trajectory memory, $g_\phi$ is the
residual critic, and $\eta$ is the minimum predicted score gain required to
switch from the baseline. Additional methodological and implementation details are provided in the \textcolor{red}{Appendix}.

\begin{figure*}[t]
    \centering
    \includegraphics[width=0.9\linewidth]{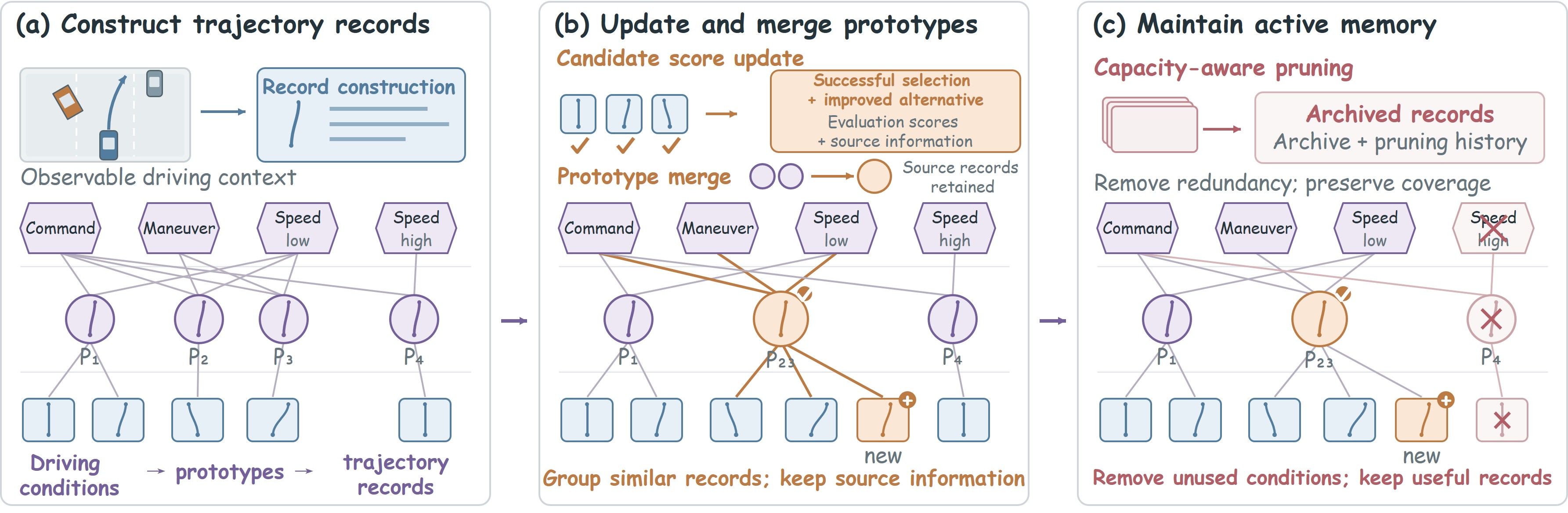}
    \caption{\textbf{Construction and maintenance of the trajectory memory.}
\textbf{(a) Construct trajectory records.} Successful selections and
improved alternatives are stored with their observable driving conditions.
\textbf{(b) Update and merge prototypes.} Candidate evaluation scores and
source information are added to the records, and similar records are
merged into prototypes.
\textbf{(c) Maintain active memory.} Capacity-aware pruning removes
redundant prototypes while preserving useful coverage. Removed records
remain archived for future memory reconstruction.}
    \label{fig:graph-evolution}
\end{figure*}

\subsection{Offline-Evaluated Trajectory Memory}
\label{sec:drivemem-memory}

Fig.~\ref{fig:graph-evolution} illustrates how DriveMem constructs and
maintains the trajectory memory. First, trajectory records are created from
observable driving conditions. Next, records with similar conditions and
trajectory shapes are merged into prototypes. Finally, redundant
prototypes are removed under the memory budget while useful coverage is
preserved.

We represent the memory as a three-level graph:
\begin{equation}
\mathcal G=
(\mathcal V_D\cup\mathcal V_P\cup\mathcal V_R,\mathcal E),
\qquad
\mathcal V_D\rightarrow\mathcal V_P\rightarrow\mathcal V_R.
\label{eq:drivemem-graph}
\end{equation}

Here, $\mathcal V_D$ contains driving-condition nodes, $\mathcal V_P$
contains prototype nodes, and $\mathcal V_R$ contains trajectory records.
A driving condition is described by the route command, the maneuver
$\mu(b_t)$ inferred from the baseline, and the ego-speed bin. A prototype
is a group of similar trajectory records. Each trajectory record stores a
trajectory, its evaluation scores, and its scene and session information.

For every candidate $\tau_{t,i}$, offline candidate evaluation provides a
benchmark-specific score vector
\[
y_{t,i}=(y_{t,i,1},\ldots,y_{t,i,M})
\]
and an aggregate planning score $y_{t,i,A}$. Here, $M$ is the number of
benchmark-specific component scores. The aggregate score $A$ denotes PDMS
for NAVSIM v1 and EPDMS for NAVSIM v2 and NAVHARD.

We use
\[
\mathcal S=\{\mathrm{NC},\mathrm{DAC},\mathrm{TTC}\}
\]
for the safety-related components. NC denotes no-at-fault collision, DAC
denotes drivable-area compliance, and TTC denotes time to collision.

Let $a_t$ denote the index selected by the current decision state. A
selected trajectory is stored as a successful selection when it satisfies
the safety requirements and reaches the required aggregate score:
\begin{equation}
y_{t,a_t,m}\geq\gamma_m^{\mathrm{safe}},
\quad \forall m\in\mathcal S,
\qquad
y_{t,a_t,A}\geq\gamma_{\mathrm{succ}},
\label{eq:drivemem-success}
\end{equation}
where $\gamma_m^{\mathrm{safe}}$ and $\gamma_{\mathrm{succ}}$ are the
safety and aggregate-score thresholds.

If the selected trajectory is not satisfactory, we search the same
candidate set for an improved alternative:
\begin{equation}
i^{\mathrm{alt}}
\in
\underset{
\substack{
i:\ y_{t,i,m}\geq y_{t,a_t,m}\\
\forall m\in\mathcal S
}
}{\arg\max}
\;
y_{t,i,A}.
\label{eq:drivemem-alternative}
\end{equation}

The alternative is stored only when
\begin{equation}
y_{t,i^{\mathrm{alt}},A}
-
y_{t,a_t,A}
>
\delta_{\mathrm{rep}},
\label{eq:drivemem-alternative-gain}
\end{equation}
where $\delta_{\mathrm{rep}}$ is the minimum required improvement. Thus,
the memory contains both successful selections and safety-preserving
improved alternatives.

Compatible records are merged into the same prototype when their driving
conditions agree, and their trajectory shapes are sufficiently close:
\begin{equation}
d_{\mathrm{traj}}(\rho_a,\rho_b)
=
\frac{1}{H}
\sum_{h=1}^{H}
\left\|
\rho^{xy}_{a,h}-\rho^{xy}_{b,h}
\right\|_2
\leq
\epsilon_{\mathrm{traj}},
\label{eq:drivemem-merge}
\end{equation}
where $\rho_a$ and $\rho_b$ are two stored trajectories. When both speed
values are available, their difference must also be smaller than
$\epsilon_v$. Each prototype preserves the scene and session information
of its member records so that records from the query scene or session can
be excluded during retrieval.

After merging, at most $B$ prototypes remain active. To preserve
underrepresented driving conditions, we rank prototypes using both their
utility and a rarity bonus. Let $\kappa(j)$ denote the route--maneuver--
speed-bin combination of prototype $j$. Its retention priority is
\begin{equation}
p_j
=
u_j+\lambda n_{\kappa(j)}^{-1/2},
\label{eq:drivemem-priority}
\end{equation}
where $u_j$ is the prototype utility, $n_{\kappa(j)}$ is the number of
prototypes with the same driving-condition combination, and $\lambda$
controls the rarity bonus. The top $B$ prototypes remain active, while
removed records are kept in the archive for possible future reconstruction.

\subsection{Candidate-Conditioned Retrieval}
\label{sec:drivemem-evidence}

At inference time, DriveMem forms a query using only information available
at the current decision:
\begin{equation}
q_t=(c_t,\mu(b_t),v_t),
\label{eq:drivemem-query}
\end{equation}
where $c_t$ is the route command, $\mu(b_t)$ is the maneuver inferred from
the baseline trajectory, and $v_t$ is the current ego speed. The query scene
and all records from the same session are excluded from retrieval.

DriveMem retrieves at most $K$ prototype references. The prototypes are
ranked by the agreement between their route command, maneuver, and speed and
those of the current query. For each retrieved reference, we compare its
trajectory with every current candidate:
\begin{equation}
\begin{aligned}
d^{xy}_{i,j}
&=
\frac{1}{H}
\sum_{h=1}^{H}
\left\|
\tau^{xy}_{t,i,h}-\rho^{xy}_{j,h}
\right\|_2,\\
d^\psi_{i,j}
&=
\frac{1}{H}
\sum_{h=1}^{H}
\left|
\operatorname{wrap}
(\psi_{t,i,h}-\psi_{j,h})
\right|,\\
\Delta d^{xy}_{i,j}
&=
d^{xy}_{i,j}-d^{xy}_{i_b,j}.
\end{aligned}
\label{eq:drivemem-geometry}
\end{equation}

These comparisons form the retrieved-trajectory feature vector
$m_{t,i}$. It records whether valid references are available, how similar
they are to candidate $i$, how many references support the candidate, and how
the candidate differs from the baseline. The retrieval stage only provides
context for the subsequent critic; it does not directly select a trajectory.
Future ground-truth trajectories and realized evaluation scores are never
used for inference-time retrieval or selection.

\subsection{Risk-Gated Trajectory Selection}
\label{sec:drivemem-selection}

The retrieved features are combined with the current candidate and
decision-time planner information. For candidate $i$, we define the critic
input as
\begin{equation}
h_{t,i}
=
\operatorname{concat}
\left(
\operatorname{vec}(\tau_{t,i}-b_t),
z_{t,i},
p_{t,i},
\xi_t,
m_{t,i}
\right),
\label{eq:drivemem-features}
\end{equation}
where $\operatorname{vec}(\tau_{t,i}-b_t)$ is the flattened trajectory
difference from the baseline, $z_{t,i}$ is the candidate embedding,
$p_{t,i}$ contains the planner's predicted trajectory scores and other
outputs, $\xi_t$ contains scene features, and $m_{t,i}$ contains the
retrieved-trajectory features. Thus, $h_{t,i}$ is the complete feature
vector supplied to the residual critic.

Let $\bar{\mathbf y}_{t,i}$ denote the normalized score vector used for
critic training, including the benchmark component scores and the aggregate
score. The aggregate component is denoted by
$\bar{y}_{t,i,A}$. The critic is trained to predict each candidate's score
change relative to the original VLA choice:
\begin{equation}
\Delta\bar{\mathbf y}_{t,i}
=
\bar{\mathbf y}_{t,i}
-
\bar{\mathbf y}_{t,i_b}.
\label{eq:drivemem-target}
\end{equation}
For the fitting set
\[
\mathcal D_{\mathrm{fit}}
=
\left\{
\left(h_{t,i},\Delta\bar{\mathbf y}_{t,i}\right)
\right\},
\]
the multi-output residual critic $g_\phi$ is fitted with the squared-error
objective
\begin{equation}
\mathcal L_{\mathrm{critic}}(\phi)
=
\frac{1}{|\mathcal D_{\mathrm{fit}}|}
\sum_{(t,i)\in\mathcal D_{\mathrm{fit}}}
\left\|
g_\phi(h_{t,i})
-
\Delta\bar{\mathbf y}_{t,i}
\right\|_2^2.
\label{eq:drivemem-critic-loss}
\end{equation}
At inference time, the predicted change in component $m$ is
\[
\hat{\delta}_{t,i,m}
=
\left[g_\phi(h_{t,i})\right]_m,
\]
and $\hat{\delta}_{t,i,A}$ denotes the predicted aggregate-score gain.

The risk gate first removes candidates whose predicted decrease in any
safety-related component is too large:
\begin{equation}
\mathcal A_t
=
\{i_b\}
\cup
\left\{
i:
\hat{\delta}_{t,i,m}
\geq
-\epsilon_{\mathrm{safe}},
\ \forall m\in\mathcal S
\right\},
\label{eq:drivemem-feasible}
\end{equation}
where $\mathcal S=\{\mathrm{NC},\mathrm{DAC},\mathrm{TTC}\}$. The baseline
index $i_b$ is always included, so the selector can fall back to the
original VLA choice.

Among the feasible candidates, DriveMem selects the one with the largest
predicted aggregate-score gain. It switches only when this gain exceeds the
calibrated threshold $\eta$:
\begin{equation}
a_t=
\begin{cases}
\displaystyle
\arg\max_{i\in\mathcal A_t}
\hat{\delta}_{t,i,A},
&
\displaystyle
\max_{i\in\mathcal A_t}
\hat{\delta}_{t,i,A}>\eta,\\[6pt]
i_b,
&\text{otherwise}.
\end{cases}
\label{eq:drivemem-select}
\end{equation}

If the predicted gain is insufficient, the safety check fails, the retrieved
features are invalid, or the critic output is invalid, DriveMem keeps the
original VLA choice. The threshold $\eta$ is selected using a separate
calibration subset.

\section{Experiments}
\label{sec:exp}

\subsection{Experimental Setup}
\label{sec:experimental-setup}

\begin{table*}[t]
\centering
\small
\caption{\textbf{Planning performance on NAVSIM v1.}
The sensor column reports the number of input cameras as
$k\times\mathrm{C}$. NC, DAC, TTC, C, and EP denote no at-fault
collisions, drivable area compliance, time to collision, comfort,
and ego progress, respectively. PDMS denotes the Predictive Driver
Model Score.}
\label{tab:navsim_v1}
\scalebox{0.9}{
\begin{tabular}{ll|c|cccccc}
\toprule
Methods & Venue & Sensors & NC$\uparrow$ & DAC$\uparrow$ & TTC$\uparrow$ & C$\uparrow$ & EP$\uparrow$ & PDMS$\uparrow$ \\
\midrule
Human & - & - & 100.0 & 100.0 & 100.0 & 99.9 & 87.5 & 94.8 \\
\midrule
\rowcolor{pink!15}

\rowcolor{green!10}
\multicolumn{9}{l}{\textit{VLA-based Methods}} \\
AutoVLA~\cite{zhou2026autovla} & NeurIPS 2025 & $3{\times}\mathrm{C}$ & 98.4 & 95.6 & \textbf{98.0} & 99.9 & 81.9 & 89.1 \\

DriveVLA-W0~\cite{li2026drivevla} & ICLR 2026 & $1{\times}\mathrm{C}$ & 98.7 & \textbf{99.1} & 95.3 & 99.3 & 83.3 & 90.2 \\
ReCogDrive~\cite{xiong2026recogdrive}& ICLR 2026& $1{\times}\mathrm{C}$& 97.9& 97.3& 94.9& 100& 87.3& 90.8 \\
ELF-VLA~\cite{luo2026unleashing}& CVPR 2026 &$1{\times}\mathrm{C}$& 98.9& 98.1& 96.0& 100 & 85.3& 91.0\\
MTDrive~\cite{li2026mtdrive}& arXiv 2026& $1{\times}\mathrm{C}$& 97.5& 98.2 & 91.8& 99.8 &\textbf{90.6}& 91.1\\
DriveWorld-VLA~\cite{liu2026driveworld} & arXiv 2026 & $3{\times}\mathrm{C}$ & 99.1 & 98.2 & 96.1 & \textbf{100.0} & 85.9 & 91.3 \\
\midrule
\rowcolor{green!10}
\textbf{DriveMem (Ours)} & - & $3{\times}\mathrm{C}$ & \textbf{99.4} & 98.3 & 97.0 & 99.7 & 85.7 & \textbf{91.6} \\
\bottomrule
\end{tabular}}

\end{table*}

\begin{table*}[t]
\centering
\small
\caption{\textbf{Planning performance on NAVSIM v2.}
NC, DAC, DDC, TLC, EP, TTC, LK, HC, and EC denote no at-fault
collisions, drivable area compliance, driving direction compliance,
traffic light compliance, ego progress, time to collision, lane
keeping, history comfort, and extended comfort, respectively.
EPDMS denotes the Extended Predictive Driver Model Score.}
\label{tab:navsim_v2}
\scalebox{0.95}{
\begin{tabular}{l|cccccccccc}
\toprule
Methods & NC$\uparrow$ & DAC$\uparrow$ & DDC$\uparrow$ & TLC$\uparrow$ & EP$\uparrow$ & TTC$\uparrow$ & LK$\uparrow$ & HC$\uparrow$ & EC$\uparrow$ & EPDMS$\uparrow$ \\
\midrule

\rowcolor{green!10}
\multicolumn{11}{l}{\textit{VLA-based Methods}} \\
ReCogDrive~\cite{xiong2026recogdrive}& 98.3& 95.2& 99.5& \textbf{99.8} & 87.1& 97.5& 96.6& \textbf{98.3}& \textbf{86.5}& 83.6 \\
DriveVLA-W0~\cite{li2026drivevla}  & 98.5 & \textbf{99.1} & 98.0 & 99.7 & 86.4 & 98.1 & 93.2 & 97.9 & 58.9 & 86.1 \\

DriveWorld-VLA~\cite{liu2026driveworld} & 98.6 & \textbf{99.1} & \textbf{99.6} & \textbf{99.8} & 87.4 & 97.9 & \textbf{97.0} & 97.8 & 78.6 & 86.8 \\
\midrule
\rowcolor{green!10}
\textbf{DriveMem} & \textbf{99.4} & 98.3 & 98.4 & 99.7 & \textbf{87.8} & \textbf{99.0} & 92.9 & 97.6 & 70.0 & \textbf{88.1} \\
\bottomrule
\end{tabular}%
}
\end{table*}

\begin{figure*}[t]
    \centering
    \includegraphics[width=0.9\linewidth]{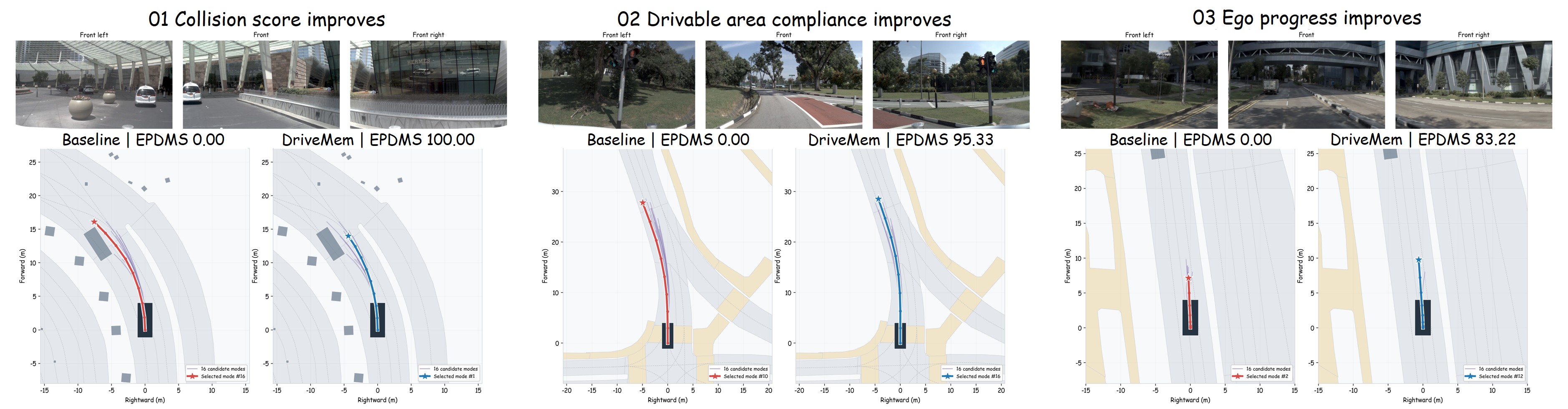}
    \caption{\textbf{Qualitative results on NAVHARD.} Each example shows three front-facing camera views and paired BEV visualizations of the trajectories selected by the VLA baseline (red) and DriveMem (blue). Faint curves indicate the shared candidate set. These examples illustrate improvements in collision avoidance, drivable-area compliance, and progress through alternative trajectory choices.}
    \label{fig:result}
\end{figure*}

\begin{figure*}
    \centering

    \begin{minipage}[t]{0.3\textwidth}
        \vspace{0pt}
        \centering
        \scriptsize
        \setlength{\tabcolsep}{2.5pt}

        \captionof{table}{\textbf{Open-loop planning on the WOD-E2E
        validation and test splits.}
        ADE@3s and ADE@5s denote average displacement error in meters over
        the respective horizons. RFS denotes the Rater Feedback Score.}
        \label{tab:wod-e2e}

        \resizebox{\linewidth}{!}{
        \begin{tabular}{lrrr}
            \toprule
            Method & ADE@3s$\downarrow$ & ADE@5s$\downarrow$ & RFS$\uparrow$ \\
            \midrule
            \multicolumn{4}{l}{\textit{(a) Validation split}} \\
            Human Driver & -- & -- & 8.13 \\
            VAD~\cite{jiang2023vad}          & 3.19 & 5.81  & 4.45 \\
            UniAD~\cite{hu2023planning}       & 6.50 & 10.81 & 5.78 \\
            RAP-DINO~\cite{feng2026rap}     & 0.97 & 2.20  & 7.91 \\

            \rowcolor{green!10}
            \textbf{DriveMem}
            & \textbf{0.61}
            & \textbf{1.70}
            & \textbf{8.02} \\

            \midrule
            \multicolumn{4}{l}{\textit{(b) Test split}} \\
            AutoVLA~\cite{zhou2026autovla}      & 1.63 & 3.59 & 6.94 \\
            DiffusionDrive~\cite{liao2025diffusiondrive}      & 1.31 & 2.99 & \textbf{7.78} \\
            dVLM-AD~\cite{ma2026dvlm}      & 1.29 & 3.02 & 7.63 \\
            HMVLM~\cite{wang2025hmvlm}        & 1.33 & 3.07 & 7.74 \\

            \rowcolor{green!10}
            \textbf{DriveMem}
            & \textbf{1.28}
            & \textbf{2.98}
            & 7.40 \\
            \bottomrule
        \end{tabular}
        }
    \end{minipage}
    \hfill
    \begin{minipage}[t]{0.69\textwidth}
        \vspace{0pt}
        \centering

        \includegraphics[width=1.0\linewidth, height=0.235\textheight]{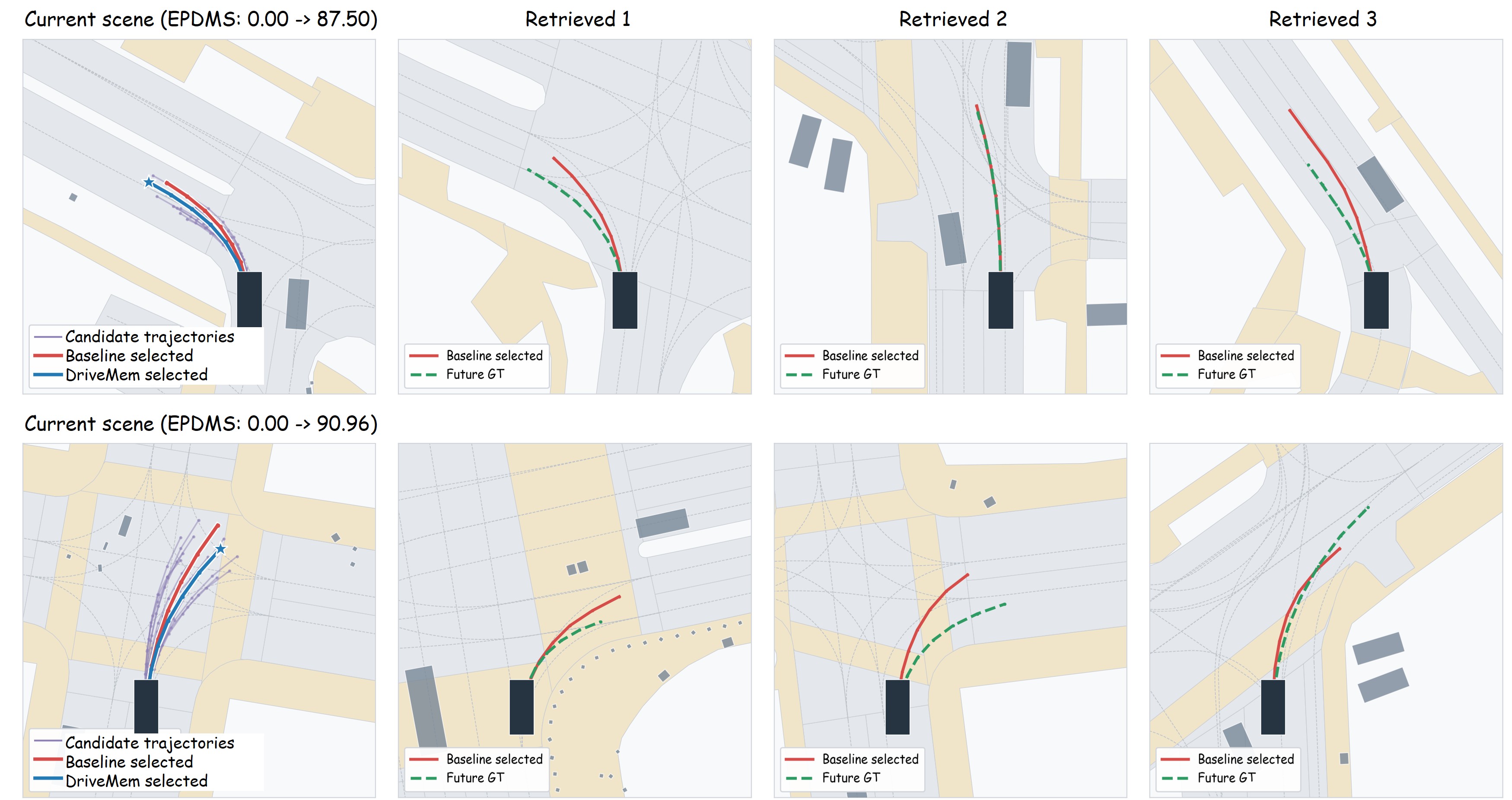}

        \captionof{figure}{\textbf{Visualization of memory retrieval for
        trajectory selection.}
        In both query scenes, DriveMem switches from the VLA baseline
to an alternative candidate, improving the scene-level EPDMS. The retrieved cases provide related
trajectory evidence.}
        \label{fig:retrieval}
    \end{minipage}
\vspace{-1em}
\end{figure*}

\textbf{Datasets.}
\textbf{NAVSIM}~\cite{dauner2024navsim} provides simulation-based planning evaluation using real driving observations from OpenScene, which is derived from nuPlan. We use the official \texttt{navtrain} and \texttt{navtest} splits for training and evaluation.
\textbf{NAVHARD}~\cite{cao2025pseudo} is the challenging evaluation split of NAVSIM v2. It combines 450 initial real observations with 5,462 synthetic follow-up observations to assess planning under deviations in position, heading, and speed. We follow its official two-stage pseudo-simulation protocol.
\textbf{WOD-E2E}~\cite{xu2026wod} contains 4,021 driving segments curated for challenging long-tail events, with 2,037 training, 479 validation, and 1,505 test segments. It provides eight surround-view cameras, high-level route commands, and ego-state history. Human-rated trajectory preferences are publicly released for the validation set. 


\noindent\textbf{Implementation Details.}
\label{sec:implementation}
DriveMem uses DriveWorld-VLA~\cite{liu2026driveworld} as the base VLA planner. Its parameters remain
frozen during candidate generation, memory construction, critic fitting, and
evaluation. For the NAVSIM-family experiments, DriveWorld-VLA generates
$n=16$ candidate trajectories, each containing $H=8$ samples over a
four-second horizon. DriveMem retrieves up to $K=8$ trajectory prototypes
and constructs an eight-dimensional retrieved-trajectory feature vector for
each candidate.

The fitting data are taken from the official NAVSIM v1 trainval fit
partition. We divide this partition into four mutually exclusive blocks of
128 scenes, with each block containing complete driving sessions. The main
fixed protocol uses one 128-scene block. The cumulative fitting budgets of
256, 384, and 512 scenes used in the memory-update analysis are formed by
combining two, three, and four blocks, respectively. We reserve a separate
set of 192 scenes for threshold calibration and 256 scenes for frozen audit
diagnostics. The fitting, calibration, audit, and NAVHARD partitions have no
overlap in their driving-session identifiers or scene tokens.

NAVHARD contains 450 initial observations and 5,462 synthetic follow-up
observations. These observations are used only for evaluation. Follow-up
observations are excluded from memory admission, critic fitting, threshold
calibration, and audit diagnostics. The follow-up observations are generated
from the same 34 source sessions as the corresponding initial observations;
therefore, excluding an overlapping source session also excludes all of its
follow-up observations. Automated checks verify that the 5,912 NAVHARD
observations are accounted for and that the source-session and scene-token
sets are consistent. During retrieval, the query scene and all records from
the same driving session are additionally excluded.

For memory admission, critic fitting, and trajectory selection, all PDM
component scores and aggregate scores are normalized to $[0,1]$. The values
reported in the tables remain on the original benchmark scale. A stored
successful selection must satisfy
\[
\gamma_{\mathrm{safe}}^{\mathrm{NC}}
=
\gamma_{\mathrm{safe}}^{\mathrm{DAC}}
=
\gamma_{\mathrm{safe}}^{\mathrm{TTC}}
=1.0,
\qquad
\gamma_{\mathrm{succ}}=0.9.
\]
An improved alternative is admitted only when it preserves all three safety
scores relative to the emitted trajectory and improves the normalized
aggregate score by more than
$\delta_{\mathrm{rep}}=0.01$. Successful selections receive a fixed utility
of $u_{\mathrm{succ}}=0.01$, whereas improved alternatives receive their
realized normalized aggregate-score improvement.

Prototype consolidation uses a trajectory-distance threshold of
$\epsilon_{\mathrm{traj}}=0.5\,\mathrm{m}$ and a speed tolerance of
$\epsilon_v=1\,\mathrm{m/s}$. Ego speed is discretized into bins of width
$\Delta_v=2\,\mathrm{m/s}$. The rarity weight is set to
$\lambda=0.25$, the categorical mismatch penalty to
$\alpha_{\mathrm{cat}}=2$, and the speed normalization factor to
$s_v=30\,\mathrm{m/s}$. The active prototype budget is set to $B=128$ in the
main experiments. The memory-capacity analysis additionally evaluates
budgets from 64 to 448.

We implement the residual critic as a multi-output
\texttt{ExtraTreesRegressor} trained on candidate-level score differences
relative to the original DriveWorld-VLA selection. At inference time, the
risk gate allows a predicted decrease of at most
$\epsilon_{\mathrm{safe}}=0.01$ in each safety metric. The switching
threshold $\eta$ is selected from the fixed grid
\[
\mathcal{G}_{\eta}
=
\{0,\,0.001,\,0.003,\,\ldots,\,0.12,\,1.0\}
\]
by maximizing the mean calibration PDMS gain, with larger values preferred in
case of a tie. The final Full DriveMem configuration uses
$\eta=0.003$. The calibration scenes are excluded from archive construction
and critic fitting. After calibration, the graph memory, critic, and
switching threshold are frozen before validation and test evaluation, and no
validation or test outcome is used to update them.

\begin{figure*}[t]
    \centering

    \begin{minipage}[t]{0.64\textwidth}
        \vspace{0pt}
        \centering
        \includegraphics[width=1.0\linewidth, height=0.14\textheight]{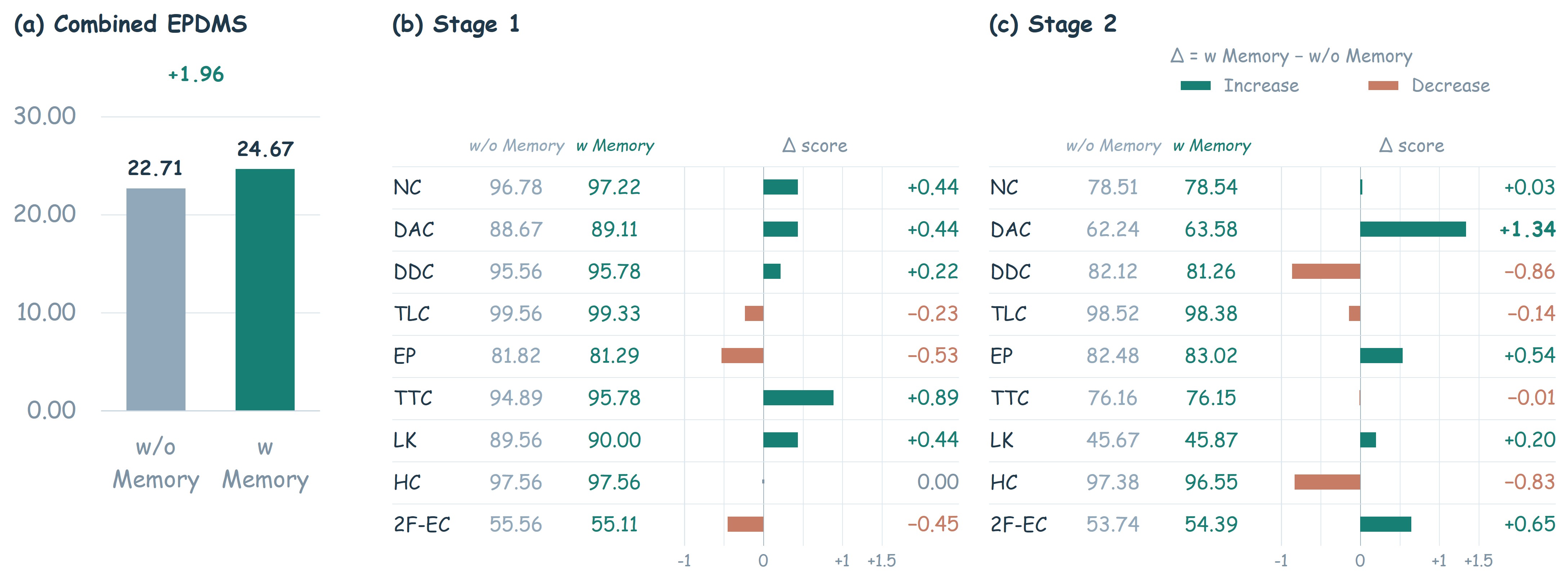}

        \captionof{figure}{\textbf{Effect of memory on NAVHARD.}
        (a) Overall EPDMS with and without memory.
        (b--c) Component scores and their changes in Stage~1 and Stage~2,
        respectively.}
        \label{fig:memory-effect}
    \end{minipage}
    \hfill
    \begin{minipage}[t]{0.35\textwidth}
        \vspace{0pt}
        \centering
        \scriptsize
        \setlength{\tabcolsep}{3pt}

        \captionof{table}{\textbf{Component ablation on NAVHARD.}
        All variants use the same frozen VLA, fitting split, memory budget,
        and threshold calibration protocol.}
        \label{tab:component-ablation}

        \resizebox{\linewidth}{!}{
        \begin{tabular}{lccc}
            \toprule
            Variant
            & Stage~1 $\uparrow$
            & Stage~2 $\uparrow$
            & Combined $\uparrow$ \\
            \midrule
            Full DriveMem
            & 72.17 & 33.54 & 24.67 \\

            w/o rarity bonus
            & 71.21 & 32.74 & 23.63 \\

            w/o memory
            & 70.81 & 33.12 & 23.79 \\

            w/o risk gate
            & 72.34 & 33.75 & 24.64 \\

            w/o repair cases
            & 70.82 & 34.14 & 24.65 \\
            \bottomrule
        \end{tabular}
        }
    \end{minipage}
\end{figure*}

\subsection{Main Results}

\textbf{NAVSIM v1.}
DriveMem achieves the highest PDMS among the VLA planners in
Table~\ref{tab:navsim_v1}, reaching 91.6. Compared with
DriveWorld-VLA, it improves NC, DAC, and TTC by 0.3, 0.1, and 0.9
points, respectively. The largest improvement is observed in TTC,
indicating that DriveMem is particularly effective at selecting
trajectories with greater temporal safety margins.

\noindent\textbf{NAVSIM v2.}
DriveMem achieves the highest EPDMS among the compared VLA planners in
Table~\ref{tab:navsim_v2}, reaching 88.1. It also obtains the best
reported scores in NC, EP, and TTC, with scores of 99.4, 87.8, and 99.0,
respectively. These results show that experience-guided selection improves
both safety and progress under the extended NAVSIM evaluation protocol.

\noindent\textbf{WOD-E2E.}
On the validation split in Table~\ref{tab:wod-e2e}, DriveMem achieves
ADE@3s of 0.61\,m and ADE@5s of 1.70\,m, improving over RAP-DINO by
0.36\,m and 0.50\,m, respectively. Its RFS reaches 8.02, close to the
human reference score of 8.13. On the test split, DriveMem obtains the
lowest reported ADE at both horizons, with 1.28\,m at 3\,s and 2.98\,m at
5\,s. Both results improve over the next-best methods by 0.01\,m.
Additional experimental results and analyses are provided in the \textcolor{red}{Appendix}.



\subsection{Qualitative Results}
\label{sec:qualitative_results}
\textbf{Qualitative Results Across Driving Objectives.}
Fig.~\ref{fig:result} qualitatively demonstrates that DriveMem improves
multiple planning objectives while selecting exclusively from the frozen
VLA's candidate set. Across 3 NAVHARD cases, DriveMem re-ranks the
existing proposals to improve collision avoidance, drivable-area
compliance, and progress. The scene-level
EPDMS improves in every example, with gains ranging from 83.22 to 100.00
points. These examples show that experience-guided selection can address
diverse failure modes through candidate re-ranking without generating new
trajectories.

\noindent \textbf{Visualization of Retrieved Experiences.} Fig.~\ref{fig:retrieval} visualizes how retrieved experience informs these trajectory switches. In both query scenes, the baseline selection receives an EPDMS of 0.00, whereas DriveMem selects another candidate from the fixed proposal set and increases the score to 87.50 and 90.96. The retrieved cases exhibit related baseline-to-outcome trajectory patterns, providing a qualitative explanation for why the memory can support a better candidate choice in the current scene.

\subsection{Ablation Studies}
\label{sec:ablations}

We conduct all ablations on NAVHARD, which
includes challenging traffic scenarios such as unprotected turns
and dense traffic. Its two-stage protocol evaluates planning on
recorded initial observations and pre-generated follow-up
observations with changes in ego position, heading, and speed.
We use this setting to assess how each component affects trajectory
selection during complex traffic interactions and when the ego state
deviates from the recorded trajectory. 

\noindent \textbf{Component ablation.} Table~\ref{tab:component-ablation} evaluates the main DriveMem components. The
full model obtains 24.67 combined EPDMS. Removing the rarity bonus causes the
largest decrease, lowering the score to 23.63, while removing retrieved
trajectory features lowers it to 23.79 and produces the largest Stage~1 drop.
Removing repair cases mainly affects Stage~1, with a smaller change in the
combined score. Removing the risk gate slightly improves both stage scores
but reduces the combined score to 24.64, showing its role in balancing the
two stages.

\noindent \textbf{Benefit of Memory-Augmented Planning.}
Fig.~\ref{fig:memory-effect} compares planning with and without memory. Adding memory increases the combined EPDMS from 22.71 to 24.67, a gain of 1.96 points. In Stage 1, TTC improves by 0.89 points, while EP decreases by 0.53 points. In Stage 2, DAC, 2F-EC, and EP improve by 1.34, 0.65, and 0.54 points, respectively, whereas DDC and HC decrease by 0.86 and 0.83 points. Overall, memory improves aggregate planning performance with trade-offs across individual metrics.

\noindent \textbf{Retrieval Quality under Different Memory Budgets.}
Table~\ref{tab:memory-capacity} evaluates retrieval quality under different memory capacities. As the capacity increases from 64 to 448, mean@8 ADE decreases from 4.66 m to 2.89 m, while the Hit@8 rate under the 1 m threshold increases from 31.39\% to 58.39\%. Top-1 ADE reaches its minimum of 2.37 m at \(B=320\), whereas mean@8 continues to improve at \(B=448\). This indicates that a larger memory improves retrieval coverage and average reference quality, even after the best top-ranked match has largely saturated.

\begin{table}[t]
\centering
\caption{\textbf{Memory capacity ablation.}
$B$ is the capacity limit.
ADE measures retrieval error relative to the query ground truth.
Hit@8 reports the percentage of queries with a top-eight reference
below the indicated ADE threshold.}
\label{tab:memory-capacity}
\small
\resizebox{\columnwidth}{!}{%
\begin{tabular}{@{}cccccccc@{}}
\toprule
\multirow{2}{*}{$B$} &
\multicolumn{3}{c}{ADE (m) $\downarrow$} &
\multicolumn{4}{c}{Hit@8 (\%) $\uparrow$} \\
\cmidrule(lr){2-4}
\cmidrule(lr){5-8}
& top-1 & mean@8 & min@8 &
$<1$\,m & $<2$\,m & $<4$\,m & $<8$\,m \\
\midrule
64    & 4.68 & 4.66 & 1.85 & 31.39 & 70.44 & 90.15 & 100.00 \\
128   & 2.48 & 4.48 & 1.36 & 43.43 & 82.12 & 98.54 & 100.00 \\
192   & 2.45 & 3.39 & 1.34 & 49.27 & 82.12 & 97.08 & 100.00 \\
256   & 2.45 & 3.19 & 1.23 & 55.11 & 85.04 & 97.45 & 100.00 \\
320  & 2.37 & 3.05 & 1.19 & 58.39 & 85.77 & 97.81 & 100.00 \\
384  & 2.44 & 2.99 & 1.21 & 55.47 & 85.04 & 97.45 & 100.00 \\
448  & 2.45 & 2.89 & 1.20 & 58.39 & 85.04 & 97.45 & 100.00 \\
\bottomrule
\end{tabular}%
}
\vspace{-2em}
\end{table}

\section{Conclusion and Limitations}
\label{sec:limits}

\textbf{Conclusion.} We introduced DriveMem, a graph-memory framework that uses replay-verified driving experiences to guide trajectory selection. Without retraining the base VLA or generating new actions, DriveMem improves planning by selecting more suitable candidates from the existing proposal set. These results demonstrate the value of experience-guided candidate selection for autonomous driving.

\noindent \textbf{Limitations and Future Work.} DriveMem selects from the fixed candidate set produced by the frozen VLA planner and cannot recover a maneuver that is not proposed. Its retrieval relies on observable context and a bounded memory, which may limit robustness in rare or distribution-shifted scenarios. Future work will explore joint trajectory generation and selection, uncertainty-aware retrieval, adaptive memory updates, and evaluation in closed-loop and real-world settings.

{
    \small
    \bibliographystyle{ieeenat_fullname}
    \bibliography{main}

@String(CVPR  = {CVPR})

@String(ICCV  = {ICCV})

@article{chen2024vadv2,
  title={Vadv2: End-to-end vectorized autonomous driving via probabilistic planning},
  author={Chen, Shaoyu and Jiang, Bo and Gao, Hao and Liao, Bencheng and Xu, Qing and Zhang, Qian and Huang, Chang and Liu, Wenyu and Wang, Xinggang},
  journal={arXiv preprint arXiv:2402.13243},
  year={2024}
}

@inproceedings{liao2025diffusiondrive,
  title={Diffusiondrive: Truncated diffusion model for end-to-end autonomous driving},
  author={Liao, Bencheng and Chen, Shaoyu and Yin, Haoran and Jiang, Bo and Wang, Cheng and Yan, Sixu and Zhang, Xinbang and Li, Xiangyu and Zhang, Ying and Zhang, Qian and others},
  booktitle={2025 IEEE/CVF Conference on Computer Vision and Pattern Recognition (CVPR)},
  pages={12037--12047},
  year={2025},
  organization={IEEE}
}

@inproceedings{xing2025goalflow,
  title={Goalflow: Goal-driven flow matching for multimodal trajectories generation in end-to-end autonomous driving},
  author={Xing, Zebin and Zhang, Xingyu and Hu, Yang and Jiang, Bo and He, Tong and Zhang, Qian and Long, Xiaoxiao and Yin, Wei},
  booktitle={2025 IEEE/CVF Conference on Computer Vision and Pattern Recognition (CVPR)},
  pages={1602--1611},
  year={2025},
  organization={IEEE}
}

@article{liu2026driveworld,
  title={Driveworld-vla: Unified latent-space world modeling with vision-language-action for autonomous driving},
  author={Liu, Lin and Song, Ziying and Jia, Caiyan and Ye, Hangjun and Hao, Xiaoshuai and Chen, Long and others},
  journal={arXiv preprint arXiv:2602.06521},
  year={2026}
}

@article{dauner2024navsim,
  title={Navsim: Data-driven non-reactive autonomous vehicle simulation and benchmarking},
  author={Dauner, Daniel and Hallgarten, Marcel and Li, Tianyu and Weng, Xinshuo and Huang, Zhiyu and Yang, Zetong and Li, Hongyang and Gilitschenski, Igor and Ivanovic, Boris and Pavone, Marco and others},
  journal={Advances in Neural Information Processing Systems},
  volume={37},
  pages={28706--28719},
  year={2024}
}

@article{li2025hydra,
  title={Hydra-mdp++: Advancing end-to-end driving via expert-guided hydra-distillation},
  author={Li, Kailin and Li, Zhenxin and Lan, Shiyi and Xie, Yuan and Zhang, Zhizhong and Liu, Jiayi and Wu, Zuxuan and Yu, Zhiding and Alvarez, Jose M},
  journal={arXiv preprint arXiv:2503.12820},
  year={2025}
}

@inproceedings{wen2024dilu,
  title={Dilu: A knowledge-driven approach to autonomous driving with large language models},
  author={Wen, Licheng and Fu, Daocheng and Li, Xin and Cai, Xinyu and Ma, Tao and Cai, Pinlong and Dou, Min and Shi, Botian and He, Liang and Qiao, Yu},
  booktitle={International Conference on Learning Representations},
  volume={2024},
  pages={34503--34522},
  year={2024}
}

@article{mao2023language,
  title={A language agent for autonomous driving},
  author={Mao, Jiageng and Ye, Junjie and Qian, Yuxi and Pavone, Marco and Wang, Yue},
  journal={arXiv preprint arXiv:2311.10813},
  year={2023}
}

@article{yan2026vision,
  title={Vision-Language-Action Autonomous Driving Agent with Language-based Memory},
  author={Yan, Kai and Chen, Xiangyu and Cao, Yulong and Naumann, Alex and Karkus, Peter and Wang, Yan and Packer, Jef and Schwing, Alex and Wang, Yuxiong and Ivanovic, Boris and others},
  journal={arXiv preprint arXiv:2609.38641},
  year={2026}
}

@article{zhao2026vladriver,
  title={VLADriver-RAG: Retrieval-Augmented Vision-Language-Action Models for Autonomous Driving},
  author={Zhao, Rui and Hu, Haofeng and Gao, Zhenhai and Liu, Jiaqiao and Fei, Gao},
  journal={arXiv preprint arXiv:2605.08133},
  year={2026}
}

@article{gutierrez2024hipporag,
  title={Hipporag: Neurobiologically inspired long-term memory for large language models},
  author={Guti{\'e}rrez, Bernal J and Shu, Yiheng and Gu, Yu and Yasunaga, Michihiro and Su, Yu},
  journal={Advances in neural information processing systems},
  volume={37},
  pages={59532--59569},
  year={2024}
}

@article{xu2026mem,
  title={A-mem: Agentic memory for llm agents},
  author={Xu, Wujiang and Liang, Zujie and Mei, Kai and Gao, Hang and Tan, Juntao and Zhang, Yongfeng},
  journal={Advances in Neural Information Processing Systems},
  volume={38},
  pages={17577--17604},
  year={2026}
}

@article{anokhin2024arigraph,
  title={Arigraph: Learning knowledge graph world models with episodic memory for llm agents},
  author={Anokhin, Petr and Semenov, Nikita and Sorokin, Artyom and Evseev, Dmitry and Kravchenko, Andrey and Burtsev, Mikhail and Burnaev, Evgeny},
  journal={arXiv preprint arXiv:2407.04363},
  year={2024}
}

@article{zhang2026g,
  title={G-memory: Tracing hierarchical memory for multi-agent systems},
  author={Zhang, Guibin and Fu, Muxin and Wang, Kun and Wan, Frank and Yu, Miao and Yan, Shuicheng},
  journal={Advances in Neural Information Processing Systems},
  volume={38},
  pages={12988--13018},
  year={2026}
}

@article{wang2026experience,
  title={Experience Memory Graph: One-Shot Error Correction for Agents},
  author={Wang, Wenjun and Fang, Yuchen and Liu, Fengrui and Liang, Zibo and Zheng, Kai},
  journal={arXiv preprint arXiv:2607.13884},
  year={2026}
}

@article{cao2025pseudo,
  title={Pseudo-simulation for autonomous driving},
  author={Cao, Wei and Hallgarten, Marcel and Li, Tianyu and Dauner, Daniel and Gu, Xunjiang and Wang, Caojun and Miron, Yakov and Aiello, Marco and Li, Hongyang and Gilitschenski, Igor and others},
  journal={arXiv preprint arXiv:2506.04218},
  year={2025}
}

@inproceedings{zeng2019end,
  title={End-to-end interpretable neural motion planner},
  author={Zeng, Wenyuan and Luo, Wenjie and Suo, Simon and Sadat, Abbas and Yang, Bin and Casas, Sergio and Urtasun, Raquel},
  booktitle={2019 IEEE/CVF Conference on Computer Vision and Pattern Recognition (CVPR)},
  pages={8652--8661},
  year={2019},
  organization={IEEE}
}

@inproceedings{yao2026drivesuprim,
  title={Drivesuprim: Towards precise trajectory selection for end-to-end planning},
  author={Yao, Wenhao and Li, Zhenxin and Lan, Shiyi and Wang, Zi and Sun, Xinglong and Alvarez, Jose M and Wu, Zuxuan},
  booktitle={Proceedings of the AAAI Conference on Artificial Intelligence},
  volume={40},
  number={14},
  pages={11910--11918},
  year={2026}
}

@inproceedings{zheng2025world4drive,
  title={World4drive: End-to-end autonomous driving via intention-aware physical latent world model},
  author={Zheng, Yupeng and Yang, Pengxuan and Xing, Zebin and Zhang, Qichao and Zheng, Yuhang and Gao, Yinfeng and Li, Pengfei and Zhang, Teng and Xia, Zhongpu and Jia, Peng and others},
  booktitle={2025 IEEE/CVF International Conference on Computer Vision (ICCV)},
  pages={28632--28642},
  year={2025},
  organization={IEEE}
}

@article{zhou2026safedrive,
  title={Safedrive: Knowledge-and data-driven risk-sensitive decision-making for autonomous vehicles with large language models},
  author={Zhou, Zhiyuan and Huang, Heye and Li, Boqi and Zhao, Shiyue and Mu, Yao and Wang, Jianqiang},
  journal={Accident Analysis \& Prevention},
  volume={224},
  pages={108299},
  year={2026},
  publisher={Elsevier}
}

@article{pei2026world4scorer,
  title={World4Scorer: Outcome-Grounded World Modeling for Autonomous Driving},
  author={Pei, Jieyuan and Lu, Meiyi and Ang, Sining and Zhao, Yubo and Hu, Zhangyi and Xu, Mingwei and Ding, Haokai and Li, Wei and You, Zihan and Zheng, Jianwei and others},
  journal={arXiv preprint arXiv:2609.36438},
  year={2026}
}

@inproceedings{wang2025rad,
  title={Rad: Retrieval-augmented decision-making of meta-actions with vision-language models in autonomous driving},
  author={Wang, Yujin and Liu, Quanfeng and Jiang, Zhengxin and Wang, Tianyi and Jiao, Junfeng and Chu, Hongqing and Gao, Bingzhao and Chen, Hong},
  booktitle={2025 IEEE/CVF Conference on Computer Vision and Pattern Recognition Workshops (CVPRW)},
  pages={3838--3848},
  year={2025},
  organization={IEEE}
}

@article{ding2025realdrive,
  title={Realdrive: Retrieval-augmented driving with diffusion models},
  author={Ding, Wenhao and Veer, Sushant and Chen, Yuxiao and Cao, Yulong and Xiao, Chaowei and Pavone, Marco},
  journal={arXiv preprint arXiv:2505.24808},
  year={2025}
}

@inproceedings{pritzel2017neural,
  title={Neural episodic control},
  author={Pritzel, Alexander and Uria, Benigno and Srinivasan, Sriram and Badia, Adria Puigdomenech and Vinyals, Oriol and Hassabis, Demis and Wierstra, Daan and Blundell, Charles},
  booktitle={International conference on machine learning},
  pages={2827--2836},
  year={2017},
  organization={PMLR}
}

@inproceedings{li2026drivevla,
  title={Drivevla-w0: World models amplify data scaling law in autonomous driving},
  author={Li, Yingyan and Shang, Shuyao and Liu, Weisong and Zhan, Bing and Wang, Haochen and Wang, Yuqi and Chen, Yuntao and Wang, Xiaoman and An, Yasong and Tang, Chufeng and others},
  booktitle={International Conference on Learning Representations},
  volume={2026},
  pages={7890--7911},
  year={2026}
}

@inproceedings{xiong2026recogdrive,
  title={Recogdrive: A reinforced cognitive framework for end-to-end autonomous driving},
  author={Xiong, Kaixin and Guo, Xiangyu and Li, Fang and Yan, Sixu and Xu, Gangwei and Zhou, Lijun and Chen, Long and Sun, Haiyang and Wang, Bing and Ma, Kun and others},
  booktitle={International Conference on Learning Representations},
  volume={2026},
  pages={157518--157556},
  year={2026}
}

@inproceedings{luo2026unleashing,
  title={Unleashing vla potentials in autonomous driving via explicit learning from failures},
  author={Luo, Yuechen and Li, Fang and Chen, Qimao and Xu, Shaoqing and Liu, Jiaxin and Song, Ziying and Yang, Zhi-xin and Wen, Fuxi},
  booktitle={Proceedings of the IEEE/CVF Conference on Computer Vision and Pattern Recognition},
  pages={24833--24842},
  year={2026}
}

@article{zhou2026autovla,
  title={Autovla: A vision-language-action model for end-to-end autonomous driving with adaptive reasoning and reinforcement fine-tuning},
  author={Zhou, Zewei and Cai, Tianhui and Zhao, Seth and Zhang, Yun and Huang, Zhiyu and Zhou, Bolei and Ma, Jiaqi},
  journal={Advances in Neural Information Processing Systems},
  volume={38},
  pages={27920--27956},
  year={2026}
}

@article{li2026mtdrive,
  title={MTDrive: Multi-turn Interactive Reinforcement Learning for Autonomous Driving},
  author={Li, Xidong and Guo, Mingyu and Xu, Chenchao and Li, Bailin and Zhu, Wenjing and Zou, Yangang and Chen, Rui and Wang, Zehuan},
  journal={arXiv preprint arXiv:2601.22930},
  year={2026}
}

@article{yuan2024rag,
  title={Rag-driver: Generalisable driving explanations with retrieval-augmented in-context learning in multi-modal large language model},
  author={Yuan, Jianhao and Sun, Shuyang and Omeiza, Daniel and Zhao, Bo and Newman, Paul and Kunze, Lars and Gadd, Matthew},
  journal={arXiv preprint arXiv:2402.10828},
  year={2024}
}

@article{yang2026auto,
  title={Auto-jepa: A latent world model of continuous intent for end-to-end autonomous driving},
  author={Yang, Jiwei and Chen, Zhengxian and Huang, Chaosheng and Li, Jun},
  journal={arXiv preprint arXiv:2607.29031},
  year={2026}
}

@article{xing2026drivevla,
  title={DriveVLA-M0: Failure-Aware Memory Augmentation for Autonomous Driving},
  author={Xing, Zebin and Zheng, Yupeng and Chen, Qiang and Wang, Linbo and Zhang, Yichen and Yang, Pengxuan and Wang, Junli and Qian, Deheng and Ye, Xiaoqing and Han, Junyu and others},
  journal={arXiv preprint arXiv:2608.10413},
  year={2026}
}

@inproceedings{xu2026wod,
  title={Wod-e2e: Waymo open dataset for end-to-end driving in challenging long-tail scenarios},
  author={Xu, Runsheng and Lin, Hubert and Jeon, Wonseok and Feng, Hao and Zou, Yuliang and Sun, Liting and Gorman, John and Tolstaya, Kate and Tang, Sarah and White, Brandyn and others},
  booktitle={Proceedings of the IEEE/CVF Conference on Computer Vision and Pattern Recognition},
  pages={3709--3718},
  year={2026}
}

@inproceedings{jiang2023vad,
  title={Vad: Vectorized scene representation for efficient autonomous driving},
  author={Jiang, Bo and Chen, Shaoyu and Xu, Qing and Liao, Bencheng and Chen, Jiajie and Zhou, Helong and Zhang, Qian and Liu, Wenyu and Huang, Chang and Wang, Xinggang},
  booktitle={2023 IEEE/CVF International Conference on Computer Vision (ICCV)},
  pages={8306--8316},
  year={2023},
  organization={IEEE}
}

@inproceedings{hu2023planning,
  title={Planning-oriented autonomous driving},
  author={Hu, Yihan and Yang, Jiazhi and Chen, Li and Li, Keyu and Sima, Chonghao and Zhu, Xizhou and Chai, Siqi and Du, Senyao and Lin, Tianwei and Wang, Wenhai and others},
  booktitle={2023 IEEE/CVF Conference on Computer Vision and Pattern Recognition (CVPR)},
  pages={17853--17862},
  year={2023},
  organization={IEEE}
}

@inproceedings{feng2026rap,
  title={Rap: 3d rasterization augmented end-to-end planning},
  author={Feng, Lan and Gao, Yang and Zablocki, Eloi and Li, Quanyi and Li, Wuyang and Liu, Sichao and Cord, Matthieu and Alahi, Alexandre},
  booktitle={International Conference on Learning Representations},
  volume={2026},
  pages={37722--37737},
  year={2026}
}

@inproceedings{ma2026dvlm,
  title={dvlm-ad: Enhance diffusion vision-language-model for driving via controllable reasoning},
  author={Ma, Yingzi and Cao, Yulong and Ding, Wenhao and Zhang, Shuibai and Wang, Yan and Ivanovic, Boris and Jiang, Ming and Pavone, Marco and Xiao, Chaowei},
  booktitle={Proceedings of the IEEE/CVF Conference on Computer Vision and Pattern Recognition},
  pages={1050--1061},
  year={2026}
}

@article{wang2025hmvlm,
  title={Hmvlm: Multistage reasoning-enhanced vision-language model for long-tailed driving scenarios},
  author={Wang, Daming and Song, Yuhao and He, Zijian and Chen, Kangliang and Pan, Xing and Deng, Lu and Gu, Weihao},
  journal={arXiv preprint arXiv:2506.05883},
  year={2025}
}
}

\clearpage

\appendix

\section{Implementation Details of DriveMem}
\label{app:implementation}

\subsection{Score Definition and Reference Admission}
\label{app:score-definition}

All component and aggregate scores used below are normalized to $[0,1]$.
The tables report scores on the original benchmark scale. For candidate
$\tau_{t,i}$, let $y_{t,i,m}$ denote component score $m$ and
$y_{t,i,A}$ denote the aggregate planning score. We use
$A=\mathrm{PDMS}$ for NAVSIM v1 and $A=\mathrm{EPDMS}$ for
NAVSIM v2 and NAVHARD. The safety-related components are
\[
\mathcal S=\{\mathrm{NC},\mathrm{DAC},\mathrm{TTC}\}.
\]

Let $a_t$ denote the candidate index selected by the current decision state.
The selection is recorded before the candidate evaluation scores are
revealed. The selected trajectory $\tau_{t,a_t}$ is stored as a successful
selection when
\begin{equation}
\begin{aligned}
y_{t,a_t,m}
&\geq \gamma_m^{\mathrm{safe}},
&&\forall m\in\mathcal S,\\
y_{t,a_t,A}
&\geq \gamma_{\mathrm{succ}}.
\end{aligned}
\label{eq:app-success}
\end{equation}
We set
\[
\gamma_{\mathrm{NC}}^{\mathrm{safe}}
=
\gamma_{\mathrm{DAC}}^{\mathrm{safe}}
=
\gamma_{\mathrm{TTC}}^{\mathrm{safe}}
=1.0,
\qquad
\gamma_{\mathrm{succ}}=0.9.
\]

If the selected trajectory does not satisfy these conditions, we search the
same candidate set for an improved alternative:
\begin{equation}
i_{\mathrm{alt}}
\in
\underset{
\substack{
i:\ y_{t,i,m}\geq y_{t,a_t,m}\\
\forall m\in\mathcal S
}
}{\arg\max}
\;
y_{t,i,A}.
\label{eq:app-repair}
\end{equation}
The alternative is stored only when
\begin{equation}
y_{t,i_{\mathrm{alt}},A}
-
y_{t,a_t,A}
>
\delta_{\mathrm{rep}},
\qquad
\delta_{\mathrm{rep}}=0.01.
\label{eq:app-repair-gain}
\end{equation}
Thus, an improved alternative must preserve all three safety scores and
increase the aggregate score relative to the current selection.

Successful selections receive a fixed utility of
$u_{\mathrm{succ}}=0.01$, while improved alternatives receive their
measured normalized aggregate-score improvement. All evaluated candidates
provide supervision for the critic, including those from scenes without an
accepted memory record. Memory admission compares alternatives with the
current selection $a_t$, whereas critic supervision compares every candidate
with the original VLA choice $i_b$.

\subsection{Graph Construction and Memory Maintenance}
\label{app:memory-details}

The memory contains driving-condition nodes, prototype nodes, and trajectory
records:
\begin{equation}
\mathcal G
=
(\mathcal V_D\cup\mathcal V_P\cup\mathcal V_R,\mathcal E),
\qquad
\mathcal V_D\rightarrow\mathcal V_P\rightarrow\mathcal V_R.
\label{eq:app-graph}
\end{equation}
Driving-condition nodes describe route commands, maneuvers inferred from the
baseline trajectory, and ego-speed bins. Each prototype groups similar
trajectory records. Each record stores a reference trajectory, evaluation
scores, scene and session identifiers, and its collection version.

A trajectory record with reference $\rho_a$ can join a prototype represented
by $\rho_b$ when their valid driving-condition fields agree and
\begin{equation}
d_{\mathrm{traj}}(\rho_a,\rho_b)
=
\frac{1}{H}
\sum_{h=1}^{H}
\left\|
\rho^{xy}_{a,h}-\rho^{xy}_{b,h}
\right\|_2
\leq\epsilon_{\mathrm{traj}},
\label{eq:app-merge}
\end{equation}
where $\epsilon_{\mathrm{traj}}=0.5\,\mathrm{m}$. When both speed values
are available, their difference must also be no larger than
$\epsilon_v=1\,\mathrm{m/s}$. Representative selection uses record utility,
recency, and identifiers. Each prototype retains the identifiers of all its
members so that session-level exclusion can be applied after merging.

Let $\kappa(j)$ denote the route--maneuver--speed-bin combination of
prototype $j$. The retention priority is
\begin{equation}
p_j
=
u_j+\lambda n_{\kappa(j)}^{-1/2},
\label{eq:app-priority}
\end{equation}
where $u_j$ is the maximum utility among its member records,
$n_{\kappa(j)}$ is the number of prototypes with the same driving-condition
combination, and $\lambda=0.25$ controls the rarity bonus. Ego speed is
discretized into bins of width $\Delta_v=2\,\mathrm{m/s}$.

At most $B$ prototypes with the highest priorities remain active. Removed
records remain in the archive for future memory reconstruction. The main
experiments use $B=128$, while the capacity analysis evaluates budgets from
64 to 448. This budget limits active prototypes rather than the complete
offline archive.

\subsection{Retrieval and Candidate-Conditioned Features}
\label{app:retrieval-details}

DriveMem forms the query
\begin{equation}
q_t=(c_t,\mu(b_t),v_t),
\label{eq:app-query}
\end{equation}
where $c_t$ is the route command, $\mu(b_t)$ is the maneuver inferred from
the baseline trajectory, and $v_t$ is the current ego speed. The query scene
and any prototype containing a record from the query session are excluded.
This exclusion checks all prototype members, including records that do not
provide the representative trajectory.

Eligible prototypes are ranked using observable driving conditions. Let
$q_j$ denote the context of prototype $j$ and $\Omega_{t,j}$ denote the
fields that are valid for both $q_t$ and $q_j$. Their retrieval distance is
\begin{equation}
d(q_t,q_j)
=
\frac{1}{|\Omega_{t,j}|}
\sum_{\ell\in\Omega_{t,j}}\delta_\ell,
\label{eq:app-distance}
\end{equation}
where
\begin{equation}
\delta_\ell=
\begin{cases}
\alpha_{\mathrm{cat}}
\mathbf 1[q_t^{(\ell)}\neq q_j^{(\ell)}],
&\ell\in\{c,\mu\},\\
((v_t-v_j)/s_v)^2,
&\ell=v.
\end{cases}
\label{eq:app-distance-components}
\end{equation}
We use $\alpha_{\mathrm{cat}}=2$ and $s_v=30\,\mathrm{m/s}$. Prototypes
without a shared valid field are discarded.

Let $\mathcal C_t$ denote the retrieved prototype set, with
$|\mathcal C_t|\leq K$ and $K=8$. For a nonempty set, we compute context
similarities and normalized weights as
\begin{equation}
s_{t,j}=\frac{1}{1+d(q_t,q_j)},
\qquad
w_{t,j}
=
\frac{s_{t,j}}
{\sum_{\ell\in\mathcal C_t}s_{t,\ell}}.
\label{eq:app-weights}
\end{equation}

For candidate $\tau_{t,i}$ and reference $\rho_j$, we compare their
positions and headings at corresponding trajectory samples:
\begin{equation}
\begin{aligned}
d^{xy}_{i,j}
&=
\frac{1}{H}
\sum_{h=1}^{H}
\left\|
\tau^{xy}_{t,i,h}-\rho^{xy}_{j,h}
\right\|_2,\\
d^\psi_{i,j}
&=
\frac{1}{H}
\sum_{h=1}^{H}
\left|
\operatorname{wrap}
(\psi_{t,i,h}-\psi_{j,h})
\right|,\\
\Delta d^{xy}_{i,j}
&=
d^{xy}_{i,j}-d^{xy}_{i_b,j}.
\end{aligned}
\label{eq:app-geometry}
\end{equation}
Here, $\operatorname{wrap}$ maps an angular difference to $[-\pi,\pi)$.
The last term describes whether candidate $i$ is closer to the reference
than the baseline is.

The eight-dimensional retrieved-trajectory feature vector $m_{t,i}$
contains: reference validity, weighted context similarity, retrieval coverage
$|\mathcal C_t|/K$, weighted mean and standard deviation of position
distance, weighted mean heading distance, weighted mean position-distance
change relative to the baseline, and minimum position distance.
The weighted statistics use $w_{t,j}$ over the retrieved references.

These features provide information for the critic rather than directly
determining the selected trajectory. Future ground-truth trajectories and
realized evaluation scores are excluded from inference-time retrieval and
selection. If no valid references are available, DriveMem retains the
original VLA choice.

\subsection{Residual Critic and Risk Gate}
\label{app:critic-details}

Following the main paper, the critic input for candidate $i$ is
\begin{equation}
h_{t,i}
=
\operatorname{concat}
\left(
\operatorname{vec}(\tau_{t,i}-b_t),
z_{t,i},
p_{t,i},
\xi_t,
m_{t,i}
\right).
\label{eq:app-critic-input}
\end{equation}
Here, $\operatorname{vec}(\tau_{t,i}-b_t)$ is the flattened trajectory
difference from the baseline, $z_{t,i}$ is the candidate embedding,
$p_{t,i}$ contains the planner's predicted trajectory scores and other
outputs, $\xi_t$ contains scene features, and $m_{t,i}$ contains the
retrieved-trajectory features. All input features are available at decision
time.

For critic training, we collect the normalized component and aggregate
scores into the full output vector
\begin{equation}
\bar{\mathbf y}_{t,i}
=
\left(
y_{t,i,1},\ldots,y_{t,i,M},y_{t,i,A}
\right)
\in[0,1]^{M+1},
\label{eq:app-score-vector}
\end{equation}
where $M$ is the number of component scores. The training target is the
score difference from the original VLA choice:
\begin{equation}
\Delta\bar{\mathbf y}_{t,i}
=
\bar{\mathbf y}_{t,i}
-
\bar{\mathbf y}_{t,i_b}.
\label{eq:app-target}
\end{equation}

The candidate-level fitting set is
\[
\mathcal D_{\mathrm{fit}}
=
\left\{
\left(h_{t,i},\Delta\bar{\mathbf y}_{t,i}\right)
\right\}.
\]
We use a multi-output \texttt{ExtraTreesRegressor} with the squared-error
objective
\begin{equation}
\mathcal L_{\mathrm{critic}}(\phi)
=
\frac{1}{|\mathcal D_{\mathrm{fit}}|}
\sum_{(h,\Delta\bar{\mathbf y})\in\mathcal D_{\mathrm{fit}}}
\left\|
g_\phi(h)-\Delta\bar{\mathbf y}
\right\|_2^2.
\label{eq:app-loss}
\end{equation}
At inference time, the predicted score change is
\begin{equation}
\hat{\boldsymbol\delta}_{t,i}=g_\phi(h_{t,i}),
\qquad
\hat{\delta}_{t,i,m}
=
\left[g_\phi(h_{t,i})\right]_m.
\label{eq:app-predicted-gain}
\end{equation}
The aggregate-score output is denoted by $\hat{\delta}_{t,i,A}$.

The safety filter retains the baseline and candidates whose predicted
decreases in all safety scores remain within the allowed tolerance:
\begin{equation}
\mathcal A_t
=
\{i_b\}
\cup
\left\{
i:
\hat{\delta}_{t,i,m}\geq-\epsilon_{\mathrm{safe}},
\ \forall m\in\mathcal S
\right\},
\label{eq:app-feasible}
\end{equation}
where $\epsilon_{\mathrm{safe}}=0.01$. DriveMem then applies the
gain threshold:
\begin{equation}
a_t=
\begin{cases}
\displaystyle
\arg\max_{i\in\mathcal A_t}\hat{\delta}_{t,i,A},
&
\displaystyle
\max_{i\in\mathcal A_t}\hat{\delta}_{t,i,A}>\eta,\\[6pt]
i_b,
&\text{otherwise}.
\end{cases}
\label{eq:app-selection}
\end{equation}
If the baseline ties with another candidate for the maximum predicted gain,
the baseline is retained. Invalid retrieved features or nonfinite critic
outputs also trigger baseline fallback. The safety filter constrains
predicted score changes; it does not guarantee the realized safety outcome.

\subsection{Recursive Updates and Threshold Calibration}
\label{app:update-details}

DriveMem can be updated across offline evaluation rounds. At round $r$, the
current decision state $\Pi_r$ remains frozen while selecting trajectories
for the next block of fitting scenes. Candidate evaluation scores are
revealed only after these selections are recorded.

Let $\mathcal V_{r+1}$ contain the newly accepted trajectory records,
$\mathcal H_r$ denote the accumulated archive, and
$\mathcal D_{\mathrm{fit}}^{(r+1)}$ denote the cumulative candidate-level
training data. An update consists of
\begin{equation}
\begin{aligned}
\mathcal H_{r+1}
&=
\mathcal H_r\cup\mathcal V_{r+1},\\
\mathcal G_{r+1}
&=
\operatorname{BuildGraph}(\mathcal H_{r+1};B),\\
g_{\phi_{r+1}}
&=
\operatorname{FitCritic}
(\mathcal D_{\mathrm{fit}}^{(r+1)},\mathcal G_{r+1}),\\
\eta_{r+1}
&=
\operatorname{Calibrate}
(g_{\phi_{r+1}},\mathcal G_{r+1},\mathcal D_{\mathrm{cal}}).
\end{aligned}
\label{eq:app-refresh}
\end{equation}
Here, $\operatorname{BuildGraph}$ merges records and selects active
prototypes, $\operatorname{FitCritic}$ fits the critic using the updated
memory, and $\operatorname{Calibrate}$ selects the switching threshold.
The main benchmark results use the fixed 128-scene fitting protocol.

Threshold calibration follows the rule in the main paper. We evaluate the
same fixed threshold grid and select the value that maximizes mean PDMS
gain over the original VLA choice on the calibration partition. Larger
thresholds are preferred in ties. The reported Full DriveMem configuration
uses $\eta=0.003$.

For the NAVSIM-family experiments, the fitting, calibration, audit, and
NAVHARD partitions have disjoint driving-session identifiers and scene
tokens. The 192-scene calibration partition is used only for threshold
selection and is excluded from archive construction and critic fitting.
The 256-scene audit partition is used only for frozen diagnostics. Before
validation and test evaluation, the graph memory, critic, and threshold are
frozen, and evaluation outcomes never update these components.

\section{Experiments}
\label{app:experiments}

The following NAVHARD experiments use the fixed fitting and evaluation
protocol described in the main paper. Unless otherwise specified, we use
128 fitting scenes, an active prototype budget of $B=128$, and up to
$K=8$ retrieved references. Threshold calibration uses the separate
192-scene calibration partition. Combined denotes the combined EPDMS
under the official NAVHARD aggregation.

\subsection{Qualitative Results on WOD-E2E}
\label{app:wod-qualitative}

\begin{figure*}[t]
    \centering
    \includegraphics[width=\linewidth]{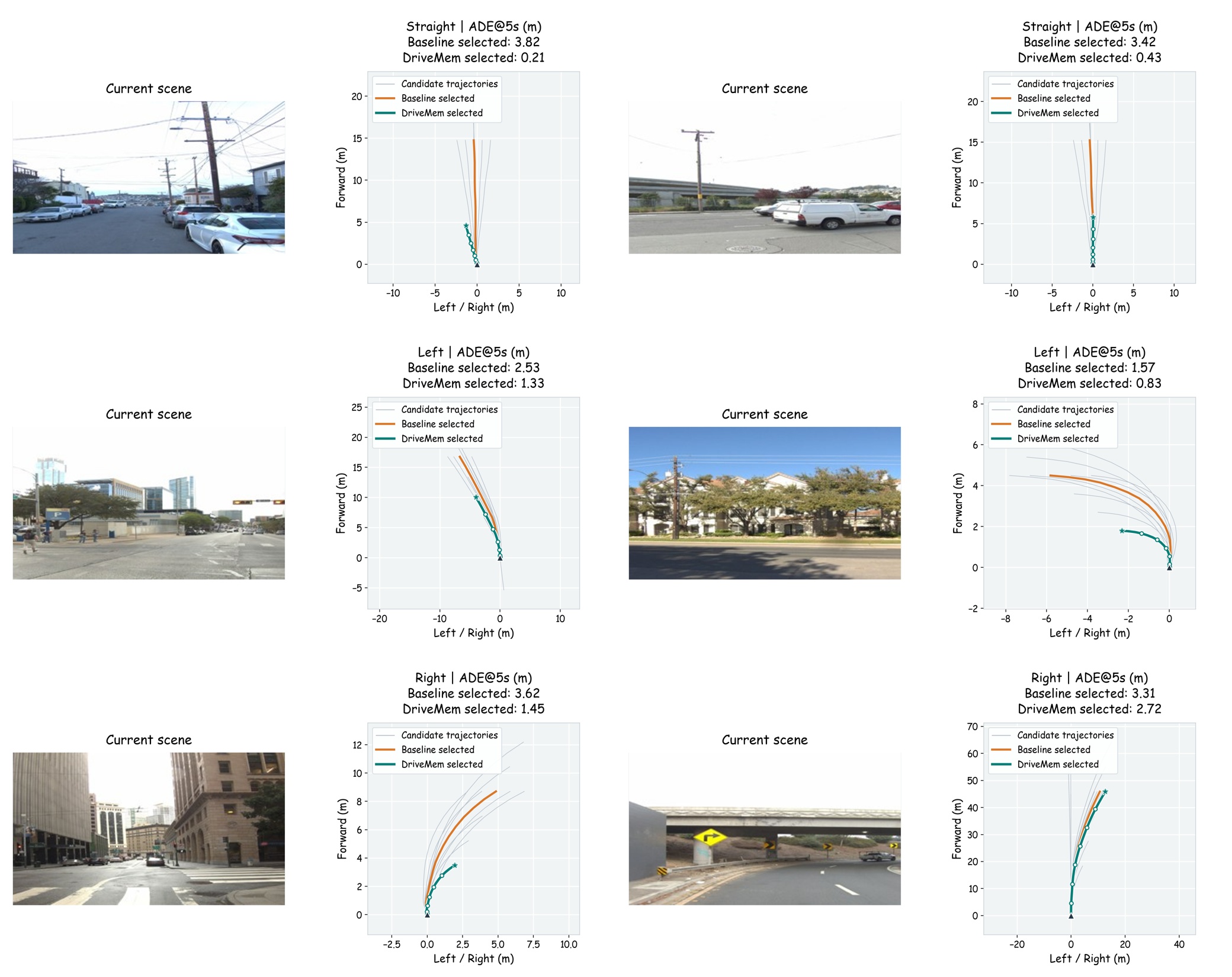}
    \caption{\textbf{Qualitative results on WOD-E2E.}
    Rows show straight-driving, left-turn, and right-turn examples.
    Gray curves denote candidate trajectories; orange and teal curves
    indicate the baseline and DriveMem selections, respectively.
    DriveMem reduces ADE@5s in all six examples by selecting alternatives
    from the same candidate set.}
    \label{fig:wod-qualitative}
\end{figure*}

Fig.~\ref{fig:wod-qualitative} presents six examples covering straight
driving, left turns, and right turns. DriveMem reduces ADE@5s in every
example, with improvements ranging from 0.59 to 3.61\,m. The selected
alternatives differ from the baseline in forward displacement and turning
shape, even when they follow the same general maneuver. These examples
illustrate improved open-loop trajectory accuracy through selection from
the existing candidate set.

\subsection{Additional Ablations and Analyses}
\label{app:ablation-studies}

\noindent\textbf{Memory Organization and Retrieval.}
We compare Full DriveMem with random retrieval and a variant without
prototype merging. Random retrieval samples eligible references instead of
ranking them by driving-condition similarity. The variant without prototype
merging retains individual trajectory records instead of grouping similar
records into prototypes. All variants follow the same query-scene and
session exclusion rules.

Table~\ref{tab:app-memory-organization} shows that Full DriveMem achieves
the highest combined EPDMS of 24.67, exceeding random retrieval by 0.89
points and the variant without prototype merging by 0.55 points. Although
the latter obtains a higher Stage~2 score, Full DriveMem performs better in
Stage~1 and overall. These results support similarity-based retrieval and
prototype merging under a fixed memory budget.

\begin{table}[t]
    \centering
    \small
    \setlength{\tabcolsep}{4pt}
    \caption{\textbf{Memory organization and retrieval.}
    All variants use the same fitting data, candidate trajectories,
    and calibration rule. Each memory retains at most 128 trajectory
    representatives and retrieves up to $K=8$ references.}
    \label{tab:app-memory-organization}
    \begin{tabular}{@{}lrrr@{}}
        \toprule
        Variant
        & Stage 1 $\uparrow$
        & Stage 2 $\uparrow$
        & Combined $\uparrow$ \\
        \midrule
        Random retrieval
        & 71.39 & 33.04 & 23.78 \\
        w/o prototype merging
        & 71.63 & 34.01 & 24.12 \\
        Full DriveMem
        & 72.17 & 33.54 & \textbf{24.67} \\
        \bottomrule
    \end{tabular}
\end{table}

\noindent\textbf{Switching Behavior and Safety.}
We keep the memory and critic fixed and change only the selection rule.
The variant without the safety filter retains the default gain threshold
$\eta=0.003$. The $\eta=0$ variant retains the safety filter and still
requires a positive predicted aggregate gain. Both variants retain the
baseline fallback rules for invalid inputs.

Table~\ref{tab:app-switching-safety} shows that removing the safety filter
increases the switch rate from 24.49\% to 28.30\%, while combined EPDMS
changes only slightly, from 24.67 to 24.64. Setting $\eta=0$ increases the
switch rate to 35.77\% and achieves a higher combined EPDMS of 25.19.
Full DriveMem makes fewer switches, although its harmful-switch and
safety-regression rates among switched decisions are slightly higher.
The default configuration therefore limits switching frequency with a
trade-off in aggregate performance. Its threshold is selected using
calibration PDMS gain; NAVHARD outcomes are used only for evaluation and
do not determine the default threshold.

\begin{table}[t]
    \centering
    \small
    \setlength{\tabcolsep}{3pt}
    \caption{\textbf{Switching behavior and safety.}
    All variants use the same frozen memory and critic.
    Switch is the percentage of decisions that replace the baseline.
    Among switched decisions, Harm is the percentage with a lower actual
    aggregate score than the baseline, and Safety reg.\ is the percentage
    with an actual decrease in any of NC, DAC, or TTC.
    These rates measure score changes rather than accident probabilities.}
    \label{tab:app-switching-safety}
    \resizebox{\columnwidth}{!}{%
    \begin{tabular}{@{}lrrrr@{}}
        \toprule
        Variant
        & Switch (\%)
        & Harm (\%) $\downarrow$
        & Safety reg.\ (\%) $\downarrow$
        & Combined $\uparrow$ \\
        \midrule
        Full DriveMem
        & 24.49 & 24.38 & 6.63 & 24.67 \\
        w/o safety filter
        & 28.30 & 23.73 & 6.34 & 24.64 \\
        $\eta=0$
        & 35.77 & 24.21 & 6.34 & \textbf{25.19} \\
        \bottomrule
    \end{tabular}}
\end{table}

\noindent\textbf{Memory Capacity and Efficiency.}
Table~\ref{tab:app-memory-efficiency} complements the retrieval-quality
analysis in the main paper by reporting final planning performance and
selector cost. Combined EPDMS varies non-monotonically with capacity.
The highest observed score is 24.72 at $B=320$, only 0.05 points above
the default $B=128$. Thus, improved retrieval similarity with a larger
memory does not necessarily produce a higher planning score.

The default setting uses 0.20\,MB of active memory and takes 3.61\,ms
per selection, compared with 0.48\,MB and 3.77\,ms at $B=320$.
Across all tested budgets, selector latency ranges from 3.54 to 3.80\,ms.
The default $B=128$ therefore provides a smaller memory footprint with
planning performance close to the best observed setting.

\begin{table}[t]
    \centering
    \small
    \setlength{\tabcolsep}{4pt}
    \caption{\textbf{Planning performance and efficiency under different
    memory budgets.}
    We fix $K=8$ and use the same fitting data and calibration rule.
    Selector latency includes retrieval, critic prediction, and gating.
    Active memory excludes the offline archive and critic.}
    \label{tab:app-memory-efficiency}
    \begin{tabular}{@{}rrrr@{}}
        \toprule
        Budget $B$
        & Combined $\uparrow$
        & \shortstack{Selector\\latency (ms)}
        & \shortstack{Active\\memory (MB)} \\
        \midrule
        64  & 23.97 & 3.54 & 0.11 \\
        128 & 24.67 & 3.61 & 0.20 \\
        192 & 24.32 & 3.66 & 0.31 \\
        256 & 22.84 & 3.70 & 0.39 \\
        320 & \textbf{24.72} & 3.77 & 0.48 \\
        384 & 23.33 & 3.80 & 0.49 \\
        448 & 23.33 & 3.76 & 0.49 \\
        \bottomrule
    \end{tabular}
\end{table}

\end{document}